\RequirePackage{fix-cm}
\PassOptionsToPackage{normalem}{ulem}
\ifdefined\pdfminorversion
\fi
\AddToHook{package/parskip/before}{\RequirePackage[subfigure]{tocloft}}
\documentclass[]{relaxed_system_lab}

\ifPDFTeX
  \usepackage[utf8]{inputenc}
\fi
\usepackage[T1]{fontenc}
\usepackage{charter}
\usepackage{flafter,placeins,needspace}
\usepackage{amsmath,amssymb}
\usepackage{graphicx,booktabs,tabularx,array,colortbl}
\usepackage{xcolor,microtype,xurl}
\usepackage{enumitem,float,tikz}

\newcommand{\method}{\textsc{Catom}}

\definecolor{catomanswerbg}{RGB}{232,243,255}
\definecolor{catomanswerlabel}{RGB}{23,68,117}
\newcommand{\rqanswer}[2]{%
  \par\begingroup
  \setlength{\fboxsep}{7pt}%
  \noindent\colorbox{catomanswerbg}{%
    \parbox{\dimexpr\linewidth-2\fboxsep\relax}{%
      \textcolor{catomanswerlabel}{\textbf{Answer to RQ#1.}}\enspace #2}}%
  \par\endgroup}
\definecolor{catomentryrule}{RGB}{161,171,180}
\definecolor{catomentrytitle}{RGB}{47,60,71}
\newmarks\catomentrymarks
\fancypagestyle{catomentries}{%
  \fancyhf{}\fancyfoot[C]{\thepage}\fancyhead[R]{\normalfont\footnotesize\color{catomentrytitle}\topmarks\catomentrymarks}}
\fancypagestyle{catomentrystart}{\fancyhf{}\fancyfoot[C]{\thepage}\fancyhead[R]{}}
\newcommand{\promptliteralchar}[1]{\hbox to .525em{\hfil{\rmfamily#1}\hfil}}
\newcommand{\promptside}{{\color{catomentryrule}\vrule width .45pt}}
\newcommand{\promptrow}[1]{\nointerlineskip\hbox to\linewidth{%
  \promptside\kern6pt#1\hfil\kern6pt\promptside}}
\newcommand{\promptline}[1]{\promptrow{\strut#1}\penalty0\relax}
\newcommand{\promptkeepline}[1]{\promptrow{\strut#1}\nobreak}
\newcommand{\promptblank}{\promptrow{\rule{0pt}{3.3pt}}\penalty0\relax}
\newcommand{\promptfamily}[1]{%
  \par\addvspace{4pt}\noindent{\normalfont\small\bfseries #1}\par\nobreak}
\newcommand{\promptphase}[3]{%
  \marks\catomentrymarks{#3}%
  \promptrow{\rule[-3.5pt]{0pt}{18pt}{\normalfont\small\bfseries\color{catomentrytitle}#1}%
    \phantomsection\label{#2}}\nobreak}
\newcommand{\promptgap}{\promptrow{\rule{0pt}{7pt}}\nobreak}
\newenvironment{openinginputs}{%
  \par\addvspace{4pt}\begingroup
  \normalfont\fontsize{9.6}{10.5}\selectfont\ttfamily\frenchspacing
  \parindent=0pt\parskip=0pt
  {\color{catomentryrule}\hrule height .45pt}\nobreak
}{%
  \promptrow{\rule{0pt}{2pt}}\nobreak
  {\color{catomentryrule}\hrule height .45pt}\endgroup\par}

\hypersetup{
  pdftitle={Beyond Model Selection: Collaborative Metacontrol for Cost-Efficient Coding Agents},
  pdfauthor={KaChun Mok, Youhe Jiang, You Peng, Ke Zhou, Shuai Di, Binhang Yuan}
}

\title{Beyond Model Selection: Collaborative Metacontrol\\for Cost-Efficient Coding Agents}
\author{KaChun Mok$^1$, Youhe Jiang$^1$, You Peng$^1$, Ke Zhou$^2$, Shuai Di$^2$, Binhang Yuan$^1$}
\affiliation{$^1$HKUST\qquad $^2$WeBank}
\abstract{Coding agents can incur substantial inference costs (i.e., token budgets) as they investigate,
edit, and test code. In this paper, we study whether two agents can decide when to
transfer control, what to communicate, and how to divide the remaining
work. Towards this end, we introduce \method{}, a protocol where the active agent
uses its frozen model to choose both task and coordination actions. Concretely,
a lower-cost agent investigates the task and decides when to make a
required handoff; and a higher-cost agent can act directly or delegate
work and specify whether the result requires review.
Across four configurations of three model pairs on Terminal-Bench~2.1 and SWE-rebench,
\method{} reduced estimated model-call costs by 33.7--79.6\% relative
to the higher-cost model alone. Observed resolve rates rose in three
settings, tied in one and fell by 0.9--7.9 percentage points in four.
At equal expected cost, \method{} exceeded the best task-independent
mixture of the evaluated within-family baselines by 1.17--2.86 points
in seven of eight settings and fell short by 1.23 points in the
remaining setting.
With GPT-6 Luna (medium) and GPT-6.1 Sol (xhigh), full \method{}
improved observed resolve rates over transfers carrying only execution
evidence by 4.5 points on Terminal-Bench and 6.3 points on SWE-rebench.
Costs fell by 18.9\% on the former and rose by 11.1\% on the latter.
}

\begin{document}
\maketitle

\section{Introduction}
\label{sec:introduction}

Coding agents often spend many turns inspecting code, editing files
and testing patches \citep{yang2024sweagent}. Even on a challenging
task, using a higher-cost model at every turn may be unnecessary.
Consider a software defect whose root cause is difficult to identify.
While diagnosing the defect may justify using a higher-cost model,
a lower-cost model may suffice to implement and test the fix once
the cause is known.
In this paper, we explore \textit{whether two coding agents decide when to transfer control and who
should finish the repair so that they spend less on model calls
while solving as many tasks as the higher-cost model alone.}

\begin{figure}[!htb]
\centering
\includegraphics[width=.90\linewidth]{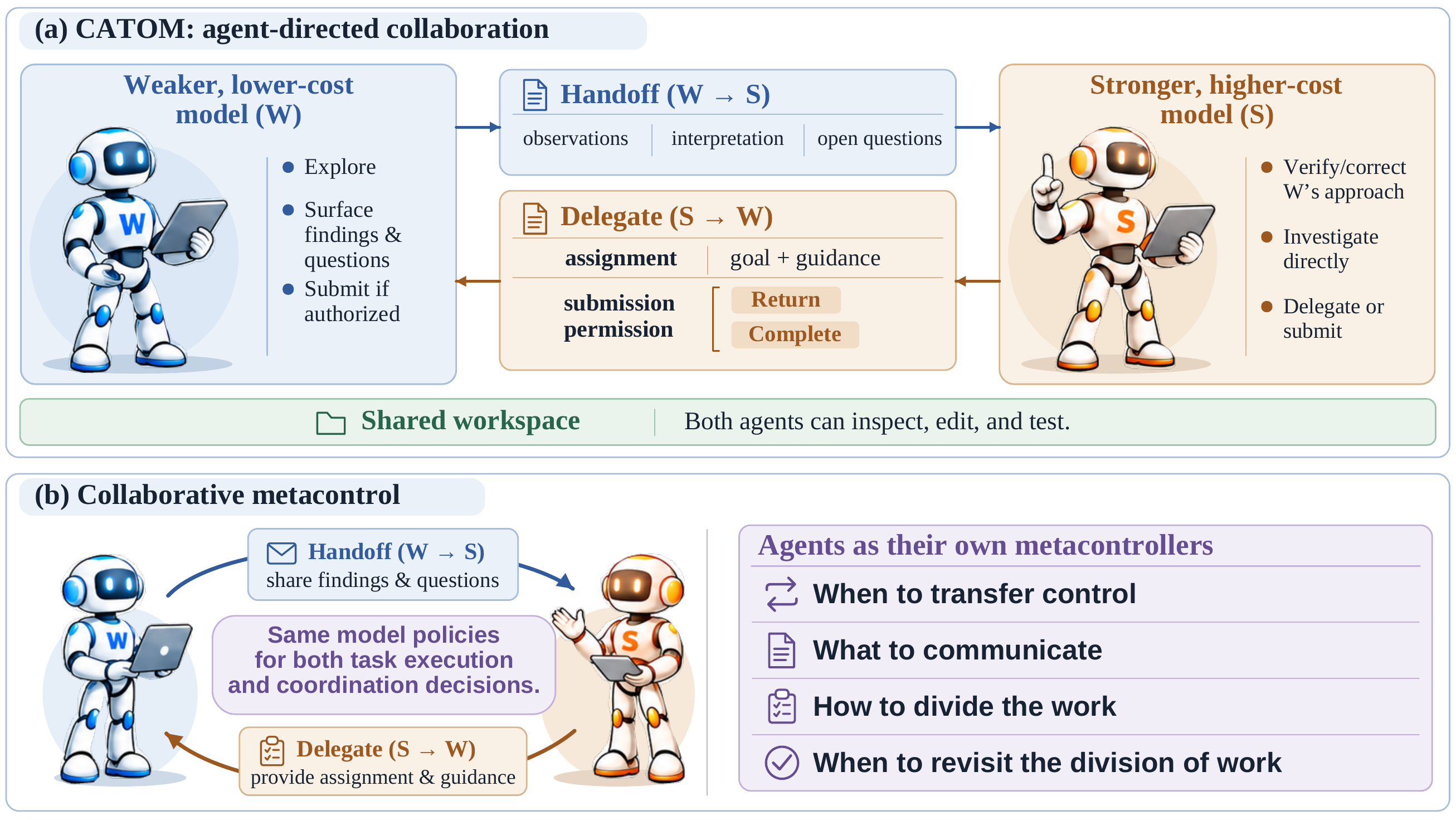}
\caption{\textbf{Coding agents as their own metacontrollers.}
(a) The labels \emph{weaker} and \emph{stronger} reflect the observed
standalone resolve rates within each pair (Table~\ref{tab:paired-results}). Under \textsf{Complete},
$S$ may omit the guidance shown here. (b) Each agent uses the same
frozen model for task and coordination actions.}
\label{fig:overview}
\end{figure}

One way to reduce LLM inference cost (i.e., token budget) is to let a router decide which
queries warrant the use of a higher-cost model
\citep{ding2024hybridllm,ong2025routellm}. For a coding task, a router
can choose a model at the outset \citep{zhou2026agentasarouter} or after an
initial investigation \citep{son2026swerouter}. In both approaches, the
choice of model remains fixed for the rest of the repair. Turn-level
routing revisits that choice as new evidence arrives
\citep{zhang2026mtrouter}. These approaches rely on a separate routing
policy, which can be trained using reward scores \citep{lu2024zooter},
preference comparisons \citep{ong2025routellm} or outcomes from previous
trajectories \citep{zhang2026mtrouter}.

We explore whether the agent itself can recognize when the evidence
warrants a handoff.
Suppose a test fails because a text field still displays its old value
after a reset. A simple check can reveal whether the underlying state
has changed. Handing off too early leaves this routine check to the
higher-cost agent. Waiting too long risks repeated attempts to repair
the wrong component. Since the agent already interprets test results
to choose its next command, we let it decide at the same point
whether to transfer control.

What the agent communicates during a control transfer can also guide the
recipient's next action. If the underlying state has reset correctly,
the lower-cost agent can report this finding and ask why the text field
still displays its old value. The higher-cost agent can then focus its
investigation on how the display is updated. When delegating the repair,
it can outline a fix and explain how to test it. It can also require
the lower-cost agent to return for review before submission. Selecting
the next model alone leaves open what to investigate, how to proceed
and whether the patch requires review.

To study this problem, we distinguish solving a
task from directing the solution process. We call the agents' joint
decisions about handoffs, assignments, and review \emph{collaborative
metacontrol}. Concretely, we investigate two questions:

\begin{quote}
\noindent\textbf{RQ1.} \emph{Without a separate routing policy or additional
model training, can two coding agents match the resolve rate of the
higher-cost model alone at lower cost?}

\noindent\textbf{RQ2.} \emph{Once agents can choose when to transfer control,
how do reports, assignments and submission permissions change resolve
rate and cost compared with sharing execution evidence alone?}
\end{quote}

We name our protocol \textbf{\method{}}, short for
\underline{C}oding \underline{A}gents as \underline{T}heir
\underline{O}wn \underline{M}etacontrollers (Figure~\ref{fig:overview}).
We use $W$ and $S$ for the agents with lower and higher per-token
prices, respectively (Appendix~\ref{app:experimental-details},
Table~\ref{tab:inference-prices}). Each uses its frozen model to decide
whether to act in the shared workspace or transfer control.
$W$ investigates first and decides when to make the required handoff
to $S$, reporting its findings and open questions. $S$ can complete the
task or assign work to $W$ with a goal and optional guidance. It also
decides whether $W$ must return for review before submission.

\textbf{To answer RQ1.}
We include four configurations of three model pairs on Terminal-Bench~2.1 (hereafter Terminal-Bench)
and SWE-rebench to evaluate \method{}. It cost 33.7--79.6\% less than
$S$ alone and matched or exceeded $S$'s observed resolve rate in four of
eight settings. In the other four, its resolve rate was 0.9--7.9
percentage points (pp) lower.
To compare alternatives on \method{}'s budget, we considered mixtures
that choose among the evaluated baselines in each family with fixed
probabilities at task entry.
At equal expected cost, \method{} exceeded the best such mixture by
1.17--2.86~pp in seven of eight settings, including all four in
which it fell short of $S$ alone.
These results show that coding agents can collaborate
cost-efficiently without a separate routing policy or additional
model training.

\textbf{To answer RQ2.}
We evaluate six protocols using GPT-6 Luna (medium) and GPT-6.1
Sol (xhigh). Our primary comparison was between full \method{} and
evidence-only transfers. In both protocols, agents choose when to
transfer control and the runtime supplies execution evidence.
Adding reports, assignments and submission permissions raised the
observed resolve rate by 4.5~pp at 18.9\% lower cost on Terminal-Bench
and by 6.3~pp at 11.1\% higher cost on SWE-rebench.
We also compared each protocol with the best baseline mixture at its
own cost. On both benchmarks, full \method{} exceeded the mixture's
expected resolve rate, whereas evidence-only transfers fell short.
These results suggest that coding agents can benefit from using
control transfers to communicate their findings and coordinate the
remaining work, even when execution evidence is already shared.

Concretely, we summarize our contributions as below:
\begin{itemize}[leftmargin=*,nosep]
\item We formulate control transfer as an action through which coding
agents can report findings, assign work and specify who may submit
(Section~\ref{sec:method}).

\item We implement and evaluate \method{} on Terminal-Bench and SWE-rebench.
Across four configurations, we compare it with the higher-cost model
alone and the best baseline mixture at equal expected cost
(Section~\ref{sec:main-results}).

\item We compare six protocols for one GPT configuration to examine how
resolve rate and cost vary with communication and work allocation
(Section~\ref{sec:protocol-ablations}).
\end{itemize}

\section{Related Work}
\label{sec:related-work}

\textbf{Task-level and turn-level model routing.}
In model routing, a separate policy selects which model will act,
either once per task or at each turn. RouteLLM learns from preference
comparisons to route queries \citep{ong2025routellm}, while RouterDC
uses contrastive learning to match queries to models \citep{chen2024routerdc}.
In coding, ACRouter uses experience from previous tasks to choose a
model \citep{zhou2026agentasarouter}.
SWE-Router first observes a lower-cost model's early turns and decides
whether to continue or restart with another model \citep{son2026swerouter}.
MTRouter revisits model selection at each turn using an outcome estimator
trained on execution trajectories \citep{zhang2026mtrouter}. In \method{},
the active agent uses its own frozen model to choose task actions,
decide when to transfer control and determine what to communicate to
the other agent.

\textbf{Delegation and control transfer.}
Prior work on delegation examines which model should start a task
and how to decide when to transfer control. EdgeWise studies which steps to delegate to a
cloud model and which parts of the interaction history to share, using
an external judge or a model trained for self-delegation
\citep{shi2026edgewise}. AgentCollab starts with a large-model planning
phase. The smaller model subsequently evaluates its progress to trigger
escalation, and recent stagnation influences the duration of the
intervention \citep{gao2026agentcollab}. AgentBaton uses a learned
detector to determine when a lower-cost model should take over the
remainder of the task \citep{li2026agentbaton}. In \method{}, the agent
transferring control can send an explicit message alongside the
execution evidence supplied by the runtime. $W$ can report findings and ask questions, while
$S$ can assign work and specify whether $W$ must return for review
before submission.

\textbf{Planning, execution and expert consultation.}
In a related line of work, one model provides a plan or expert advice
while another carries out the task.
SwiftSage combines a lightweight action model with language-model
planning \citep{lin2023swiftsage}. Plan-and-Act pairs a planner with
an executor \citep{erdogan2025planandact}. In VeriMAP, the planner also
specifies the criteria for verifying the result of each subtask
\citep{xu2026verimap}. Aider's architect mode separates solution design
from code editing \citep{aider2024architect}. An executor can also seek
advice as needed through Anthropic's Advisor Tool \citep{anthropic2026advisor}.
ARIA learns when to consult an advisor \citep{sowietzki2026aria}, and
SWE-Prot\'{e}g\'{e} trains a coding model to request and use expert
guidance while retaining control of the repair \citep{kon2026sweprotege}.
In \method{}, $S$ can both guide $W$ and work directly on the repair
by inspecting the repository, editing code and running tests.

\textbf{Task allocation in multi-agent systems.}
Separating planning from execution is one way to divide work among
agents. Agents can also specialize in different stages of software
development. ChatDev uses specialized agents for software design,
coding and testing \citep{qian2024chatdev}, while SWE-Adept assigns
one agent to locate the code relevant to an issue and another to
implement the fix \citep{he2026sweadept}. MasRouter selects a
collaboration mode for each task and assigns each agent a role and a
model \citep{yue2025masrouter}. Roles can also change during execution.
PairCoder assigns one agent to write code and the other to review it.
The two agents switch roles at fixed intervals or after repeated
requests for revision \citep{chen2026paircoder}. In orchestrator--worker
systems, a designated agent decomposes the task, delegates and combines
results \citep{anthropic2024effectiveagents,anthropic2025multiagent}.
AOrchestra dynamically configures executors, their assignments, tools
and contexts \citep{ruan2026aorchestra}. In \method{}, both agents
can direct and carry out the repair. $W$ decides when to make the required
handoff to $S$, and $S$ decides which parts of the remaining work to
perform directly and which to delegate to $W$.

\section{Method}
\label{sec:method}

\begin{figure}[!htb]
    \centering
    \includegraphics[width=.94\linewidth,trim=9bp 14bp 9bp 5bp,clip]{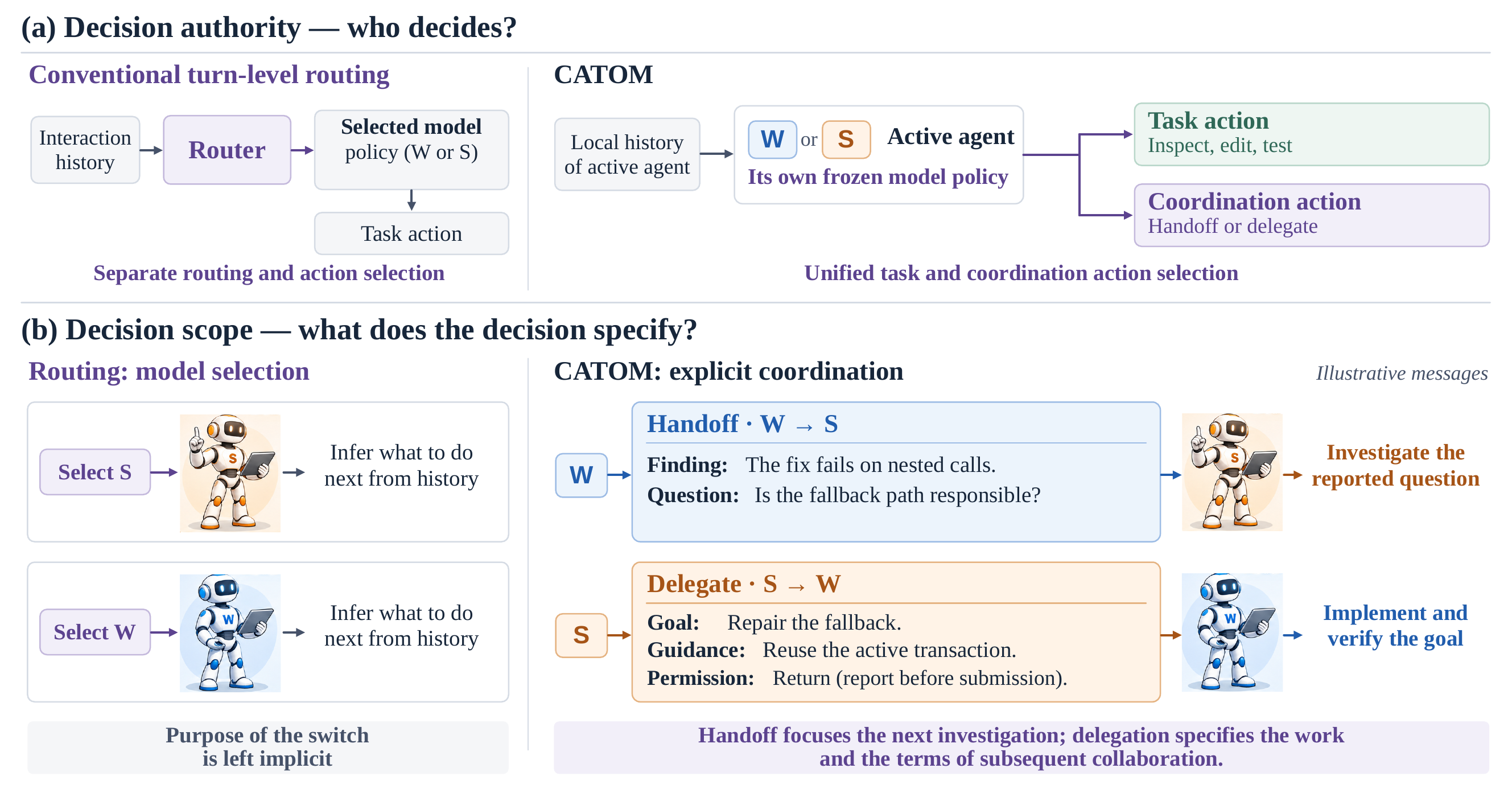}
    \caption{\textbf{Two decisions in collaborative metacontrol.}
    (a)~\textbf{Decision authority (RQ1).} A router selects a model
    each turn. In \method{}, the active agent decides when to hand
    over control. (b)~\textbf{Decision scope (RQ2).} A question can
    guide an investigation. An assignment can require a return for review.}
    \label{fig:allocation-contrast}
\end{figure}

We design \method{} around two decisions illustrated in
Figure~\ref{fig:allocation-contrast}. The first is when to transfer
control. We let the active agent use the same frozen model to choose
between a task action and a transfer. For RQ1, we evaluate the resulting
protocol against the higher-cost model acting alone.

The second decision is what information and authority to pass to the
other agent.
We separate the evidence that the runtime supplies automatically from
the reports, assignments and permissions that agents can send. For RQ2,
we vary these options while keeping the agents in charge of transfer
timing. We first formalize both decisions in a shared workspace and
then describe the rules that govern each agent's actions.

\FloatBarrier
\subsection{Problem Formulation}
\label{sec:problem-formulation}

\textbf{Task execution.}
We represent a task $x\sim\mathcal{D}$ by its instructions and initial
workspace. A single agent $m$ uses its model $\pi_{\theta_m}$ and
history $h_t$ to propose an action $u_t$ \citep{yao2023react}. We
denote the accepted action by $a_t$ and set $a_t=\bot$ if the runtime
rejects the proposal. The set $\mathcal{A}_{\mathrm{task}}$
includes inspection, editing, testing and submission.
\begin{equation}
    u_t \sim \pi_{\theta_m}(\cdot \mid h_t),
    \qquad a_t\in\mathcal{A}_{\mathrm{task}}\cup\{\bot\}.
    \label{eq:task-action}
\end{equation}
With two agents, we also record who acts at each turn and whether
the runtime accepts the proposal. Over $T$ turns we obtain the trajectory
\begin{equation}
    \tau=\bigl(x,(m_t,u_t,a_t,o_{t+1})_{t=0}^{T-1}\bigr),
    \qquad m_t\in\{W,S\},
    \label{eq:trajectory}
\end{equation}
where $m_t$ identifies the active agent and $o_{t+1}$ denotes the
resulting tool output, transferred context or controller feedback.
When the runtime rejects a proposal, it provides corrective feedback
and asks the agent to try again. We count each model response as one
turn, including retries during format recovery. 

\textbf{Cost and task success.}
We use $q(x,\tau)\in\{0,1\}$ to record whether the verifier accepts
the solution. We count all model calls for execution, coordination
and format recovery in the estimated cost $c(\tau)$, including those
on unresolved tasks. We evaluate a strategy $\Pi$ by its success
probability and expected cost,
\begin{equation}
    Q(\Pi)=\mathbb{E}_{x,\tau}[q(x,\tau)],
    \qquad C(\Pi)=\mathbb{E}_{x,\tau}[c(\tau)],
    \label{eq:cost-success}
\end{equation}
where $\tau\sim\Pi(\cdot\mid x)$. For RQ1, we use $S$ alone ($\Pi_S$)
as the reference. We seek the least costly strategy in
$\mathcal{P}_{\mathrm{collab}}$ whose success probability falls no
more than $\epsilon\geq 0$ below $Q(\Pi_S)$.
\begin{equation}
    \underset{\Pi\in\mathcal{P}_{\mathrm{collab}}}{\operatorname{minimize}}
    \quad C(\Pi)
    \qquad\text{subject to}\quad Q(\Pi)\geq Q(\Pi_S)-\epsilon.
    \label{eq:objective}
\end{equation}
On a benchmark of $N$ tasks, we report the percentage of tasks resolved
and the total cost across all $N$ tasks. A tolerance of $\epsilon$ in
Eq.~(\ref{eq:objective}) corresponds to $100\epsilon$ percentage points.
We use this objective to interpret the observed trade-offs in
Section~\ref{sec:main-results}, without fixing a tolerance or claiming
that \method{} attains the optimum.

\textbf{From turn-level routing to agent-directed transfers.}
We now consider how a strategy chooses which agent acts.
In turn-level routing, a separate policy $\rho$ selects the model
from the trajectory prefix $\widetilde h_t$ \citep{zhang2026mtrouter}.
We write $\Phi_m$ for the function that constructs the selected
model's context. The model then proposes a task action.
\begin{equation}
    m_t\sim\rho(\cdot\mid\widetilde h_t),
    \qquad
    u_t\sim\pi_{\theta_{m_t}}
    \bigl(\cdot\mid\Phi_{m_t}(\widetilde h_t)\bigr).
    \label{eq:routing}
\end{equation}
In \method{}, we let the active agent retain control across turns and
choose a transfer as one of its actions. We extend its action space
with role-specific coordination actions $\mathcal{A}_{\mathrm{coord}}^m$.
Because permission to submit can change after a transfer, we distinguish
the full action space $\mathcal{A}^m$ from the subset permitted at
stage $s_t$.
\begin{equation}
    \mathcal{A}^{m}(s_t)\subseteq\mathcal{A}^{m}
    =\mathcal{A}_{\mathrm{task}}\cup\mathcal{A}_{\mathrm{coord}}^{m},
    \qquad m\in\{W,S\}.
    \label{eq:action-space}
\end{equation}
We keep each model's parameters $\theta_m^{(0)}$ frozen and supply
instructions $I_m(s_t)$ for its role and current stage.
Appendix~\ref{app:collaboration-prompts} shows how these instructions
extend the shell interface. Given its local history $h_t^{m_t}$, the
active agent proposes an action according to
\begin{equation}
    u_t\sim\pi_{\theta_{m_t}^{(0)}}
    \bigl(\cdot\mid h_t^{m_t},I_{m_t}(s_t)\bigr),
    \qquad a_t\in\mathcal{A}^{m_t}(s_t)\cup\{\bot\}.
    \label{eq:active-agent}
\end{equation}
The controller validates the proposal against the current permissions.
An accepted workspace action leaves the agent in control. An accepted
transfer activates the other agent.

\textbf{Transfer content and interaction histories.}
With two agents, the sender's identity determines the recipient.
For RQ2, we use $z$ for the message that agent $m$ sends to $m'$
when it transfers control.
\begin{equation}
    \mathsf{Transfer}(m',z)\in\mathcal{A}_{\mathrm{coord}}^m,
    \qquad m'\in\{W,S\}\setminus\{m\}.
    \label{eq:transfer}
\end{equation}
We distinguish $z$ from the execution evidence $E_t$ that the runtime
attaches automatically. Appendix~\ref{app:handoff-evidence} describes
how we truncate local observations and transferred outputs.
When the controller accepts the transfer, it appends both components
to the recipient's own history.
\begin{equation}
    m_{t+1}=m',
    \qquad h_{t+1}^{m'}=h_t^{m'}\oplus(E_t,z).
    \label{eq:history}
\end{equation}
Here $\oplus$ denotes concatenation. We maintain separate histories
so that each agent can resume its own investigation in the shared
workspace. The sender's history, including its outgoing action, persists
while it is inactive. Thus a returning agent sees the new
evidence and message alongside its earlier observations.

\subsection{CATOM}
\label{sec:collaboration-protocol}

We implement Eq.~(\ref{eq:transfer}) with two actions that reflect the
different decisions facing the agents. When $W$ hands control to $S$,
it communicates what it has learned or where it needs help in a
message $R$. When $S$ delegates work to $W$, it specifies an assignment
$G$ and a submission permission $B$. We write these actions as
\begin{equation}
\begin{aligned}
    \mathsf{Handoff}(R)
    &\equiv \mathsf{Transfer}(S,R)
    \in\mathcal{A}_{\mathrm{coord}}^W,\\
    \mathsf{Delegate}(G,B)
    &\equiv \mathsf{Transfer}(W,(G,B))
    \in\mathcal{A}_{\mathrm{coord}}^S.
\end{aligned}
\label{eq:coordination}
\end{equation}
We distinguish the goal of an assignment from the authority to submit
the result. Every $G$ specifies a goal and may include guidance.
Under $B=\mathsf{Return}$, $W$ must report back to $S$ before submission.
Under $B=\mathsf{Complete}$, $W$ can submit independently or ask for
further help. Table~\ref{tab:protocol-stages} gives the available
actions at each stage.

\begin{table}[!htb]
\centering
\caption{\textbf{Actions and submission permissions in full \method{}.}
Only the active agent can use tools. Each delegation names a goal.
The \texttt{lesson} field conveys guidance.}
\label{tab:protocol-stages}
\small
\renewcommand{\arraystretch}{1.12}
\begin{tabularx}{\linewidth}{@{}>{\raggedright\arraybackslash}p{.235\linewidth}>{\raggedright\arraybackslash}X@{}}
\toprule
\textbf{Active agent and stage} & \textbf{Actions and consequences} \\
\midrule
$W$, no tool result &
Investigate the task. $W$ must obtain a tool result before initiating
a handoff. A failed command also yields a result. \\
\addlinespace
$W$, after a result &
Continue investigating or send a plain-text \texttt{PROGRESS}
report to $S$ without a command. Submission requires a prior handoff. \\
\addlinespace
$S$, on any visit &
Inspect, edit, test, submit or delegate.
\texttt{teach\_weak(lesson, practice\_goal)} assigns bounded work under
$\mathsf{Return}$. Both \texttt{guide\_to\_completion(lesson, goal)}
and \texttt{release\_weak(goal)} authorize $\mathsf{Complete}$. \\
\addlinespace
$W$, $\mathsf{Return}$ &
Perform the assignment and send \texttt{return\_to\_strong(report)}.
The controller forwards an attempted submission to $S$ for review. \\
\addlinespace
$W$, $\mathsf{Complete}$ &
Finish and submit independently or request assistance with
\texttt{ask\_strong(question)}. \\
\bottomrule
\end{tabularx}
\end{table}

\textbf{Initial investigation and handoff.}
We initialize each agent with its own task context and give $W$ control
first. We require a handoff before submission so that $S$ has an
opportunity to check the proposed direction. We ask $W$ to investigate before editing and to report its
observations, open questions and proposed next steps
(Appendix~\ref{app:entry-examples}). After obtaining a tool result,
$W$ decides when to hand off. If all commands so far were successful
inventory checks (e.g., \texttt{ls} or \texttt{git status}), the
controller defers the first handoff request and asks $W$ to investigate
further. During this stage, three consecutive format errors or three
consecutive violations of the handoff protocol trigger an automatic
transfer to $S$, even before the first tool result.
A run can exhaust its budget before $S$ acts
(Table~\ref{tab:inference-limits}).

\textbf{Execution evidence and the comparison for RQ2.}
At the initial handoff, $S$ receives $W$'s report or, in the case
of an automatic transfer, the reason for the transfer. At each transfer,
we include the newly executed Bash commands, exit codes and output
excerpts in $E_t$. After the initial
handoff, we also attach a source diff on SWE-rebench or file-change
metadata on Terminal-Bench.

To test what the agents' messages and permissions add, we compare
full \method{} with \emph{evidence-only transfers} in
Section~\ref{sec:protocol-ablations}.
Both agents still choose when to transfer, retain their own histories and
can use tools directly. They receive $E_t$, and $W$ can still signal a
need for help. We remove $W$'s reports and questions along with $S$'s
assignments, guidance and required returns. The comparison therefore
tests these options together (Table~\ref{tab:protocol-ablation}).

\begin{figure}[!htb]
    \centering
    \includegraphics[width=\linewidth]{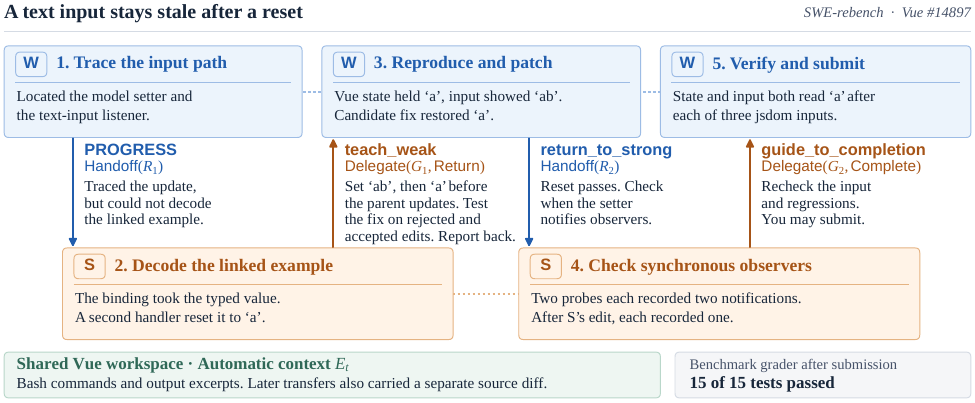}
    \caption{\textbf{One execution on Vue \#14897 (SWE-rebench).}
    The numbered segments follow GPT-6 Luna (medium, $W$) and
    GPT-6.1 Sol (xhigh, $S$). Dotted lines trace persistent histories.
    Arrows paraphrase the messages and assignments. The bottom strip
    shows the evidence attached automatically and the verifier outcome.}
    \label{fig:collaborative-trajectory}
\end{figure}

\textbf{Example.}
We illustrate the distinction with the text-field reset in
Figure~\ref{fig:collaborative-trajectory}. Under $\mathsf{Return}$,
$W$ reproduces the defect and tries a fix. Its command output shows
that the field now resets correctly. Its message $R_2$ raises a separate
question about when the setter notifies observers. Two probes by $S$
reveal duplicate notifications. After correcting the patch, $S$ uses
$\mathsf{Complete}$ to let $W$ verify and submit it.

\FloatBarrier
\section{Experiments}
\label{sec:experiments}
\raggedbottom

Our empirical evaluation is organized as follows: In Section~\ref{sec:evaluation-setup}, we introduce the benchmarks, model
pairs and baselines and explain how we estimate costs. For RQ1, we compare
\method{} with the higher-cost model alone across eight settings,
then ask what baseline mixtures can achieve at \method{}'s cost
(Section~\ref{sec:main-results}). For RQ2, we compare six protocols
for one configuration of the GPT pair to examine how reports, delegation and review
affect resolve rate and cost (Section~\ref{sec:protocol-ablations}).

\subsection{Evaluation Setup}
\label{sec:evaluation-setup}

\textbf{Benchmarks and metrics.}
We evaluate all 89 tasks in Terminal-Bench~2.1 \citep{merrill2026terminalbench}
and all 111 tasks from 65 repositories in the frozen July 2026 snapshot of
SWE-rebench \citep{badertdinov2025swerebench} (Harbor revision~1).
Appendix~\ref{app:experimental-details} identifies the frozen task set
and documents the evaluation settings.
Within each benchmark, all strategies use the same task packages and
official verifiers. The \emph{observed resolve rate} is the percentage of
tasks that pass verification. We report rate differences in percentage points.

\textbf{Model pairs and configurations.}
A configuration specifies a model pair and the reasoning effort of each model.
A setting combines one configuration with one benchmark.
We list $W$ first and give reasoning effort in parentheses. We pair
GPT-6 Luna (medium) with GPT-6.1 Sol (medium or xhigh), GLM-5.3-Flash
(low) with GLM-5.3 (max), and Qwen3.8-Flash (low) with Qwen3.8-Max
(xhigh). Within a setting, all two-model strategies use the same
models and reasoning efforts.

\textbf{Baselines.}
We compare \method{} with standalone models and two turn-level
routing policies implemented in MTRouter \citep{zhang2026mtrouter}.
\emph{(i)~Standalone models.} We run each model alone. In all eight
settings, $S$ has a higher observed resolve rate than $W$
(Table~\ref{tab:paired-results}). Both GPT configurations share the
Luna (medium) reference. We also evaluate Luna (xhigh) alone.
\emph{(ii)~Uniform random routing.} The router selects each model
with probability $1/2$ independently at every turn, so consecutive
turns can use the same model.
\emph{(iii)~MTRouter.} The router selects the model with the higher
predicted outcome score given the interaction history. For each
configuration, we train MTRouter on trajectories from the other
benchmark.\footnote{Training
uses 333 SWE-rebench trajectories for evaluation on Terminal-Bench and
267 Terminal-Bench trajectories for evaluation on SWE-rebench. Each
source task contributes two standalone trajectories and one from
uniform random routing. Collaboration trajectories are excluded
(Appendix~\ref{app:experimental-details}).}

\Needspace{3\baselineskip}
\textbf{Execution framework and prompts.}
All strategies use a common framework built on \href{https://github.com/SWE-agent/mini-swe-agent}{mini-SWE-agent}
\citep{yang2024sweagent}. In both turn-level routing baselines, the two
models share a single interaction history. In \method{}, each agent
maintains its own interaction history and receives instructions for its
role and current stage. Thus, our end-to-end comparisons with the
routing baselines reflect differences in both the coordination policy
and the context each model receives. In preliminary runs, GLM and Qwen did not
consistently follow the role instructions used for the GPT pair. We
therefore made the division of work more explicit for these two model
families. Appendix~\ref{app:collaboration-prompts} provides example
prompts and the model-specific adaptations.

\textbf{Budgets and costs.}
The per-task spending threshold is USD~3 for GPT and USD~20 for GLM
and Qwen. Both agents in \method{} share the task budget.
We limit each SWE-rebench run to 250 model calls and impose no
model-call limit on Terminal-Bench (Table~\ref{tab:inference-limits}).
We estimate total model-call cost in USD using the prices in
Table~\ref{tab:inference-prices}. Totals include execution, coordination
and format recovery across resolved and unresolved tasks. We exclude
the costs of training MTRouter and computing its embeddings and scores.
We express cost changes as percentages of the comparator's cost.

\subsection{Cost and Resolve Rate across Eight Settings (RQ1)}
\label{sec:main-results}

\begin{table}[!htb]
\centering
\caption{\textbf{Two comparisons for each configuration.}
Rate is the percentage of tasks resolved and cost is the benchmark total in USD.
Savings and $\Delta$ rate compare \method{} with $S$ alone.
The last column compares \method{} with the best baseline mixture at
\method{}'s expected cost. Both configurations of the GPT pair use Luna (medium). The row
identifies Sol's reasoning effort.}
\label{tab:main-comparisons}
\small
\setlength{\tabcolsep}{4pt}
\renewcommand{\arraystretch}{1.12}
\begin{tabular*}{\linewidth}{@{\extracolsep{\fill}}lrrrrrrr@{}}
\toprule
& \multicolumn{2}{c}{$S$ alone} & \multicolumn{2}{c}{Full \method{}}
& \multicolumn{2}{c}{Relative to $S$} & Frontier \\
\cmidrule(lr){2-3}\cmidrule(lr){4-5}\cmidrule(lr){6-7}\cmidrule(l){8-8}
Configuration & Rate (\%) & Cost (\$) & Rate (\%) & Cost (\$) & $\Delta$ rate (pp) & Savings & Gap (pp)\\
\midrule
\multicolumn{8}{@{}l}{\textbf{Terminal-Bench 2.1} \enspace (89 tasks)}\\
GPT (medium) & 77.5 & 5.99 & 77.5 & 3.97 & $0.0$ & 33.7\% & $+1.78$\\
GPT (xhigh) & 80.9 & 15.26 & 85.4 & 8.53 & $+4.5$ & 44.1\% & $+2.70$\\
GLM & 86.5 & 109.43 & 83.1 & 39.89 & $-3.4$ & 63.6\% & $+1.31$\\
Qwen & 89.9 & 80.69 & 82.0 & 32.77 & $-7.9$ & 59.4\% & $+2.67$\\
\midrule
\multicolumn{8}{@{}l}{\textbf{SWE-rebench} \enspace (111 tasks)}\\
GPT (medium) & 61.3 & 13.32 & 59.5 & 7.07 & $-1.8$ & 46.9\% & $+2.86$\\
GPT (xhigh) & 64.0 & 41.09 & 65.8 & 24.15 & $+1.8$ & 41.2\% & $+1.96$\\
GLM & 63.1 & 221.37 & 62.2 & 45.05 & $-0.9$ & 79.6\% & $+1.17$\\
Qwen & 54.1 & 454.20 & 58.6 & 94.62 & $+4.5$ & 79.2\% & $-1.23$\\
\bottomrule
\end{tabular*}
\end{table}

\textbf{Comparison with standalone models.}
\method{} costs 33.7--79.6\% less than $S$ alone across the eight
settings (Table~\ref{tab:main-comparisons}). Its observed resolve rate
increases in three settings, ties in one and falls by 0.9--7.9~pp in
four. Even within a family, the trade-off depends on the task set
and reasoning effort. On SWE-rebench, collaboration with Sol (medium)
gives up 1.8~pp relative to Sol (medium) alone, whereas collaboration
with Sol (xhigh) gains 1.8~pp relative to Sol (xhigh) alone.

For GPT, we also examine whether increasing Luna's reasoning effort
alone can match the resolve rate of collaboration. Luna (xhigh) costs
less than \method{} with both agents at medium effort but falls short
by 10.1~pp on Terminal-Bench and 6.3~pp on SWE-rebench
(Table~\ref{tab:paired-results}).

\textbf{Comparison at equal expected cost.}
Consider drawing one strategy at the start of each task from a fixed
distribution independent of the task. Following \citet{hu2024routerbench},
we define the \emph{baseline frontier} $F(c)$ as the highest expected
resolve rate of such mixtures at expected total cost exactly $c$.
Each pool includes the two turn-level routers for that configuration and all
evaluated standalone configurations in the same family, four for GPT and two each
for GLM and Qwen (Appendix~\ref{app:experimental-details}).

At its observed rate $r$ and cost $c$, \method{} has a positive gap
$r-F(c)$ of 1.17--2.86~pp in seven of eight settings
(Table~\ref{tab:frontier-details} and Figure~\ref{fig:baseline-convex-frontier}).
On Terminal-Bench with Qwen, \method{} records its largest shortfall
relative to $S$ alone (7.9~pp) yet exceeds the baseline frontier by
2.67~pp. On SWE-rebench with Qwen, \method{} exceeds $S$'s observed
resolve rate by 4.5~pp but falls short of the frontier by 1.23~pp.

\textbf{Comparison at matched resolve rate.}
In six settings, \method{} costs 8.6--35.2\% less than the least costly
mixture matching its rate (Table~\ref{tab:frontier-details}).
On SWE-rebench with Qwen, the corresponding mixture costs USD~86.72
compared with USD~94.62 for \method{}.
On SWE-rebench with Luna (medium) and Sol (xhigh), \method{} achieves
a higher resolve rate at lower cost than the baseline mixture with the
highest attainable rate (65.77\% at USD~24.15 versus 63.96\% at USD~24.81).

\rqanswer{1}{Without a separate router, \method{} costs 33.7--79.6\% less than $S$ alone.
It matches or exceeds $S$'s observed resolve rate in four of eight
settings and falls short by \mbox{0.9--7.9~pp} in the other four.
At equal expected cost, \method{} exceeds the baseline frontier by
1.17--2.86~pp in seven of eight settings.
These results show that coding agents can collaborate
cost-efficiently without a separate routing policy or
additional~model~training.}

\subsection{What Communication and Work Allocation Add (RQ2)}
\label{sec:protocol-ablations}

We compare six protocols using GPT-6 Luna (medium) and GPT-6.1 Sol
(xhigh). Table~\ref{tab:protocol-ablation} summarizes the coordination
options available in each protocol. Protocols A--D vary messages and
delegation options while keeping direct workspace access and optional
help available. E removes $S$'s ability to act in the workspace, while
F limits $S$ to a single intervention.
For each ablation, we revise the prompts and enforce the corresponding
restrictions in the controller. In B, $W$ uses an empty report
and argument-free follow-up actions. In C, $S$ can transfer control
back with an argument-free \texttt{release\_weak}.

\begin{table}[!htb]
\centering
\caption{\textbf{Coordination options and outcomes for Luna (medium) and Sol (xhigh).}
Each check mark denotes an available option. Rates are percentages of
tasks resolved and costs are benchmark totals in USD. The last two
rows provide external comparisons.}
\label{tab:protocol-ablation}
\small
\renewcommand{\arraystretch}{1.04}
\setlength{\tabcolsep}{2.7pt}
\begin{tabular*}{\linewidth}{@{\extracolsep{\fill}}llccccc rrrr@{}}
\toprule
&& \multicolumn{2}{c}{$W$} & \multicolumn{3}{c}{$S$}
& \multicolumn{2}{c}{Terminal-Bench} & \multicolumn{2}{c}{SWE-rebench}\\
\cmidrule(lr){3-4}\cmidrule(lr){5-7}\cmidrule(lr){8-9}\cmidrule(l){10-11}
& Protocol & Msg. & Help & Tools & Goal & Return & Rate & Cost & Rate & Cost\\
\midrule
A & Evidence-only transfers & -- & \checkmark & \checkmark & -- & -- & 80.9 & 10.52 & 59.5 & 21.74\\
B & No reports or questions from $W$ & -- & \checkmark & \checkmark & \checkmark & \checkmark & 79.8 & 8.65 & 64.9 & 23.17\\
C & No assignments or required returns & \checkmark & \checkmark & \checkmark & -- & -- & 80.9 & 8.98 & 58.6 & 20.22\\
\textbf{D} & \textbf{Full \method{}} & \checkmark & \checkmark & \checkmark & \checkmark & \checkmark & \textbf{85.4} & 8.53 & \textbf{65.8} & 24.15\\
E & No workspace actions by $S$ & \checkmark & \checkmark & -- & \checkmark & \checkmark & 79.8 & 7.52 & 59.5 & 15.18\\
F & Single intervention by $S$ & \checkmark & -- & \checkmark & \checkmark & -- & 79.8 & \textbf{6.95} & 63.1 & \textbf{12.87}\\
\midrule
& \multicolumn{6}{l}{Uniform random routing per turn} & 82.0 & 7.75 & 64.0 & 24.81\\
& \multicolumn{6}{l}{Sol (xhigh) alone} & 80.9 & 15.26 & 64.0 & 41.09\\
\bottomrule
\end{tabular*}
\par\smallskip\raggedright\footnotesize
\emph{Msg.} $W$ sends reports or questions with the automatic evidence.
\emph{Help.} $W$ can request assistance again after release, even without
question text. \emph{Tools.} $S$ can inspect, edit and test.
\emph{Goal.} $S$ assigns work with optional guidance.
\emph{Return.} $S$ can require $W$ to return before submission.
\end{table}

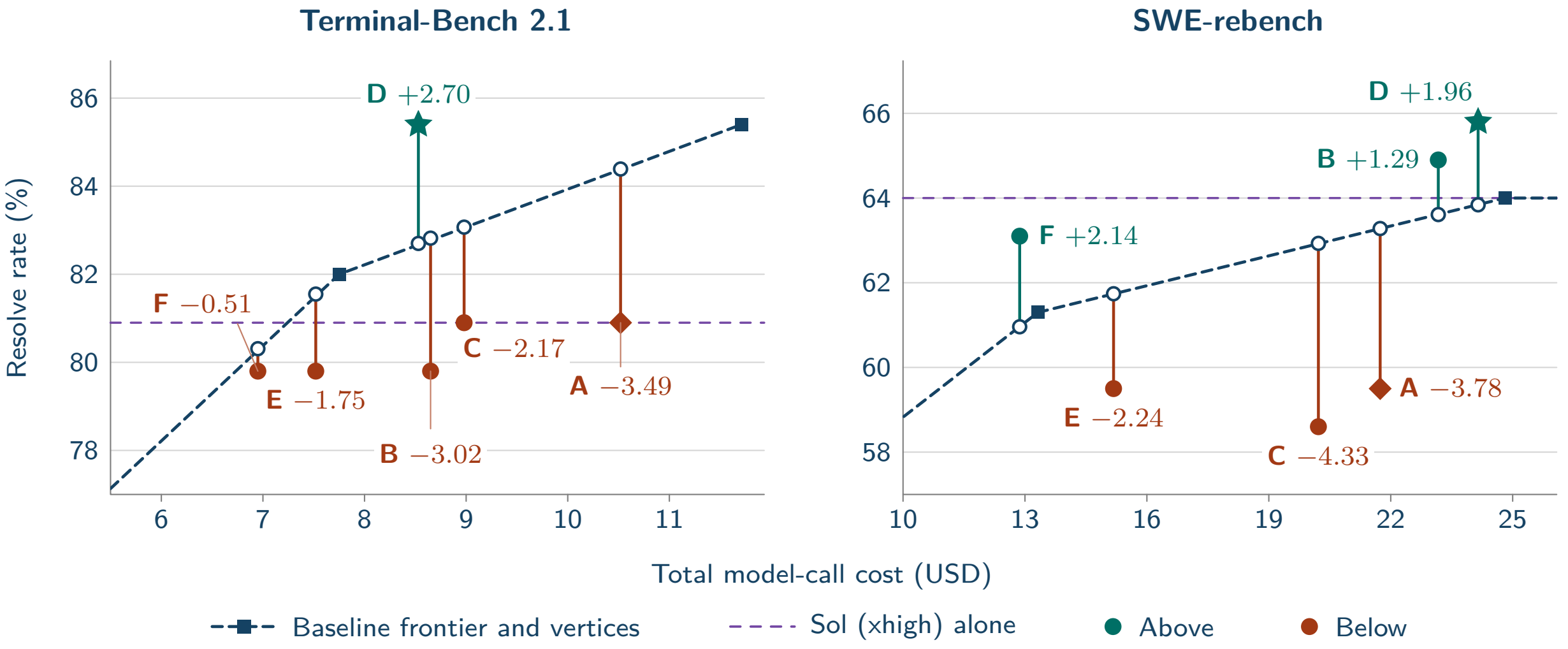
\begin{figure}[!htb]
\centering
% The identifiers refer to the protocol table. Inputs are the displayed
% costs and rates. Gap labels come from the original ablation plot, which
% uses the unrounded results. All coordinates use linear scales.
\begin{tikzpicture}[x=1pt,y=1pt,font=\sffamily\footnotesize,
    every node/.style={inner sep=1.4pt},line cap=round,line join=round]
\definecolor{rateink}{HTML}{154263}
\definecolor{gain}{HTML}{006F65}
\definecolor{loss}{HTML}{A23914}
\definecolor{refink}{HTML}{7448A4}
\color{rateink}
\def\abaxes#1#2#3#4#5#6#7{%
  \def\xx##1{(##1-#1)*#2}\def\yy##1{(##1-#3)*#4}
  \foreach \v in {#5}{
    \draw[black!16] (0,{\yy{\v}})--(193,{\yy{\v}});
    \node[left=2pt] at (0,{\yy{\v}}) {\v};}
  \foreach \v in {#6}{
    \draw[black!50] ({\xx{\v}},0)--++(0,-2);
    \node[below=3pt] at ({\xx{\v}},0) {\v};}
  \draw[black!50] (0,128)--(0,0)--(193,0);
  \node[font=\small\sffamily\bfseries] at (96,140) {#7};}
\def\abref#1{\draw[refink,dashed,line width=.65pt] (0,{\yy{#1}})--(193,{\yy{#1}});}
\def\vertex#1#2{\fill[rateink] ({\xx{#1}},{\yy{#2}}) ++(-1.9,-1.9) rectangle ++(3.8,3.8);}
\def\gappt#1#2#3#4#5#6#7{%
  \coordinate (p) at ({\xx{#2}},{\yy{#3}});
  \coordinate (b) at ({\xx{#2}},{\yy{#3-(#4)}});
  \draw[#5,line width=.85pt] (p)--(b);
  \draw[rateink,fill=white,line width=.75pt] (b) circle (1.9pt);
  \if A#1\fill[#5] (p) ++(0,3.4)--++(3.4,-3.4)--++(-3.4,-3.4)--++(-3.4,3.4)--cycle;
  \else\if D#1\fill[#5] (p) ++(90:4.4) -- ([shift={(126:2.1)}]p)
  --([shift={(162:4.4)}]p)--([shift={(198:2.1)}]p)--([shift={(234:4.4)}]p)
  --([shift={(270:2.1)}]p)--([shift={(306:4.4)}]p)--([shift={(342:2.1)}]p)
  --([shift={(18:4.4)}]p)--([shift={(54:2.1)}]p)--cycle;
  \else\fill[#5] (p) circle (2.5pt);\fi\fi
  \node[text=#5,fill=white,anchor=#6] at ([yshift=#7pt]p) {\textbf{#1} $#4$};}
\node[rotate=90] at (-27,64) {Resolve rate (\%)};
\begin{scope}
  \abaxes{5.5}{30}{77}{13}{78,80,82,84,86}{6,7,8,9,10,11}{Terminal-Bench 2.1}
  \abref{80.9}
  \begin{scope}
    \clip (0,0) rectangle (193,128);
    \draw[rateink,line width=.9pt,densely dashed]
    ({\xx{1}},{\yy{67.4}})
      --({\xx{7.75}},{\yy{82.0}})--({\xx{11.71}},{\yy{85.4}});
  \end{scope}
  \vertex{7.75}{82.0}\vertex{11.71}{85.4}
  \gappt{A}{10.52}{80.9}{-3.49}{loss}{north}{-14}
  \gappt{B}{8.65}{79.8}{-3.02}{loss}{north}{-20}
  \gappt{C}{8.98}{80.9}{-2.17}{loss}{north west,xshift=-2pt}{-3}
  \gappt{D}{8.53}{85.4}{+2.70}{gain}{south}{4}
  \gappt{E}{7.52}{79.8}{-1.75}{loss}{north}{-4}
  \gappt{F}{6.95}{79.8}{-0.51}{loss}{south east}{15}
  \draw[loss!65] ({\xx{6.95}},{\yy{79.8}}) -- ++(-6,14);
  \draw[loss!65] ({\xx{10.52}},{\yy{80.9}}) -- ++(0,-13);
  \draw[loss!65] ({\xx{8.65}},{\yy{79.8}}) -- ++(0,-17);
\end{scope}
\begin{scope}[xshift=234pt]
  \abaxes{10}{12}{57}{12.5}{58,60,62,64,66}{10,13,16,19,22,25}{SWE-rebench}
  \abref{64}
  \begin{scope}
    \clip (0,0) rectangle (193,128);
    \draw[rateink,line width=.9pt,densely dashed]
    ({\xx{2.45}},{\yy{53.2}})--({\xx{13.32}},{\yy{61.3}})
      --({\xx{24.81}},{\yy{64}})--({\xx{41.09}},{\yy{64}});
  \end{scope}
  \vertex{13.32}{61.3}\vertex{24.81}{64}
  \gappt{A}{21.74}{59.5}{-3.78}{loss}{west,xshift=4pt}{0}
  \gappt{B}{23.17}{64.9}{+1.29}{gain}{east,xshift=-4pt}{0}
  \gappt{C}{20.22}{58.6}{-4.33}{loss}{north}{-4}
  \gappt{D}{24.15}{65.8}{+1.96}{gain}{south east}{4}
  \gappt{E}{15.18}{59.5}{-2.24}{loss}{north}{-4}
  \gappt{F}{12.87}{63.1}{+2.14}{gain}{west,xshift=4pt}{0}
\end{scope}
\node at (210,-24) {Total model-call cost (USD)};
\draw[densely dashed,line width=.9pt] (30,-39)--(49,-39);
\fill (37.5,-41) rectangle (41.5,-37);
\node[right] at (52,-39) {Baseline frontier and vertices};
\draw[refink,dashed,line width=.7pt] (183,-39)--(202,-39);
\node[right] at (205,-39) {Sol (xhigh) alone};
\fill[gain] (296,-39) circle (2.5pt);
\node[right] at (302,-39) {Above};
\fill[loss] (354,-39) circle (2.5pt);
\node[right] at (360,-39) {Below};
\end{tikzpicture}
\caption{\textbf{Gaps to the baseline frontier (pp).} Segments compare
each protocol in Table~\ref{tab:protocol-ablation} with the frontier
at its cost. Squares mark vertices. Dashed horizontal lines show Sol
(xhigh) alone at USD~15.26 and USD~41.09, respectively.}
\label{fig:ablation-frontier}
\end{figure}

\textbf{Comparison with evidence-only transfers.}
In the primary comparison (A versus D in
Table~\ref{tab:protocol-ablation}), both agents can use tools and
initiate transfers. Both protocols retain automatic evidence $E_t$,
separate histories and the option for $W$ to request further help.
Full \method{} adds reports and questions from $W$, assignments from $S$
and the option to require a return. Its observed resolve rate is
4.5~pp higher at 18.9\% lower cost on Terminal-Bench and 6.3~pp higher
at 11.1\% higher cost on SWE-rebench. To account for these differences in cost, we compare each protocol with the best baseline mixture at its own cost. On both benchmarks, full \method{} lies above the baseline frontier, whereas evidence-only transfers lie below it (Figure~\ref{fig:ablation-frontier}).

\textbf{Reports and assignments.}
We first examine what $W$'s reports and questions add with and
without $S$'s delegation options. When $S$ can assign work and
require a return, the difference in observed resolve rate associated
with $W$'s messages (D versus B) is $+5.6$~pp on Terminal-Bench and
$+0.9$~pp on SWE-rebench. Without these delegation options (C versus A),
the differences are $0.0$ and $-0.9$~pp, respectively.
We next examine what $S$'s delegation options add with and without
$W$'s messages. We evaluate the ability to assign work, provide
guidance and require a return together. When $W$ can communicate its
findings (D versus C), enabling these options corresponds to gains of
4.5~pp on Terminal-Bench and 7.2~pp on SWE-rebench. Without $W$'s
messages (B versus A), the corresponding differences are $-1.1$ and
$+5.4$~pp, respectively. On both benchmarks, the observed gain associated with each set of
options is larger when the other is available. This pattern suggests
that reports and assignments play complementary roles in collaboration.

\textbf{Direct execution and subsequent review.}
When $S$ can assign work and require a return but cannot act in the
workspace (E), the observed resolve rate falls by 5.6~pp on
Terminal-Bench and 6.3~pp on SWE-rebench relative to full \method{}.
The cost also decreases on both benchmarks.
Even when $S$ can guide $W$ and review its work, allowing $S$ to
investigate, edit and test directly appears to improve the resolve rate.
Limiting $S$ to a single intervention (F) yields the lowest cost
among the six protocols on both benchmarks. This intervention can
span several turns, during which $S$ can act directly in the workspace
and provide guidance. Once $S$ delegates, $W$ must finish independently,
removing both mandatory returns and optional requests for further help.
Relative to full \method{}, the observed resolve rate falls by 5.6~pp
on Terminal-Bench and 2.7~pp on SWE-rebench.
Keeping $S$ available for review or further assistance after delegation
may therefore improve the resolve rate at the expense of higher
model-call costs.

\textbf{Cost and resolve rate across protocols.}
Full \method{} achieves the highest observed resolve rate among the six
protocols on both benchmarks (Table~\ref{tab:protocol-ablation}). On
Terminal-Bench, it also costs less than A--C. The two less costly
protocols, E and F, each fall short of full \method{} by 5.6~pp. On
SWE-rebench, all five ablations cost less than full \method{}, with
resolve rates lower by 0.9--7.2~pp. Full \method{} is the only protocol that matches or exceeds Sol's
observed resolve rate at lower cost on both benchmarks. Comparing each
protocol with the baseline frontier at its own cost, only full \method{}
lies above the frontier on Terminal-Bench, while B, D and F do so on
SWE-rebench (Figure~\ref{fig:ablation-frontier}).

\FloatBarrier

\rqanswer{2}{With Luna (medium) and Sol (xhigh), full \method{}
outperforms evidence-only transfers by 4.5~pp in observed resolve
rate at 18.9\% lower cost on Terminal-Bench and by 6.3~pp at
11.1\% higher cost on SWE-rebench.
On both benchmarks, full \method{} lies above the baseline frontier,
whereas evidence-only transfers lie below it.
These results suggest that coding agents can benefit from using
control transfers to communicate their findings and coordinate the
remaining work, even when execution evidence is~already~shared.}

\FloatBarrier
\Needspace{16\baselineskip}
\section{Conclusion}
\label{sec:conclusion}

We studied whether two coding agents can reduce model-call cost while
maintaining the resolve rate of the higher-cost model alone. In
\method{}, each agent uses its own frozen model to choose between
acting in the shared workspace and transferring control. This lets
the agents decide when to switch without a separate router.
The lower-cost agent investigates first and decides when to make the
required handoff. Its report explains what it has learned and what
remains uncertain, supplementing the command records that the runtime
shares automatically. The higher-cost agent can investigate directly,
finish the repair or delegate a specific goal. When delegating, it
can require the other agent to return for review or authorize it to
submit the solution independently.
Across four configurations of three model pairs on two benchmarks, \method{} reduced estimated
model-call cost by 33.7--79.6\% relative to the higher-cost model alone.
It matched or exceeded that model's observed resolve rate in four
settings and fell short by 0.9--7.9~pp in four. With Luna (medium)
and Sol (xhigh), adding reports and delegation options to evidence-only
transfers raised the observed rate by 4.5~pp at 18.9\% lower cost on
Terminal-Bench and by 6.3~pp at 11.1\% higher cost on SWE-rebench.

\bibliographystyle{plainnat}
\bibliography{references}

\clearpage
\appendix
\numberwithin{equation}{section}
\numberwithin{table}{section}
\numberwithin{figure}{section}
\section{Experimental Details}
\label{app:experimental-details}
\raggedbottom

\textbf{Frozen evaluation set.}
We use the 111 tasks from 65 repositories in Harbor's July 2026
SWE-rebench snapshot. The dataset identifier is
\nolinkurl{ibragim-badertdinov/swe-rebench-07-2026} (revision~1).
The registry version is \nolinkurl{574acb72-70aa-46fb-8758-0a814a5eb213}. 

\begin{table}[!htb]
\centering
\caption{\textbf{Resolve rates and estimated total model-call costs.}
Panel A reports individual models. Panel B uses the indicated model pairs and reasoning efforts.
The $\Delta$ rows give changes in resolve rate (percentage points) and cost
(percent) relative to $S$ alone.}
\label{tab:paired-results}
\small
\setlength{\tabcolsep}{4pt}
\renewcommand{\arraystretch}{1.13}
\begin{tabularx}{\linewidth}{Xrrrr}
\toprule
 & \multicolumn{2}{c}{\textbf{Terminal-Bench~2.1}}
 & \multicolumn{2}{c}{\textbf{SWE-rebench}} \\
\cmidrule(lr){2-3}\cmidrule(lr){4-5}
\textbf{Model configuration / strategy} & Resolve rate (\%) & Cost (\$)
 & Resolve rate (\%) & Cost (\$) \\
\midrule
\multicolumn{5}{@{}l}{\textbf{A. Single-model execution}} \\
GPT-6 Luna (medium)       & 57.3 & 0.74   & 39.6 & 1.06 \\
GPT-6 Luna (xhigh)        & 67.4 & 1.00   & 53.2 & 2.45 \\
GPT-6.1 Sol (medium)      & 77.5 & 5.99   & 61.3 & 13.32 \\
GPT-6.1 Sol (xhigh)       & 80.9 & 15.26  & 64.0 & 41.09 \\
GLM-5.3-Flash (low)       & 75.3 & 5.89   & 49.5 & 3.88 \\
GLM-5.3 (max)             & 86.5 & 109.43 & 63.1 & 221.37 \\
Qwen3.8-Flash (low)       & 69.7 & 4.65   & 45.9 & 5.59 \\
Qwen3.8-Max (xhigh)       & 89.9 & 80.69  & 54.1 & 454.20 \\
\midrule
\multicolumn{5}{@{}l}{\textbf{B. Two-model execution}} \\
\addlinespace[2pt]
\multicolumn{5}{@{}l}{\textit{GPT-6 Luna (medium) + GPT-6.1 Sol (medium)}} \\
\quad Uniform random routing    & 77.5 & 4.61   & 57.7 & 11.30 \\
\quad MTRouter            & 73.0 & 3.81   & 54.1 & 7.77 \\
\rowcolor[rgb]{0.94,0.94,0.99}
\quad \textbf{\method{}} & 77.5 & 3.97   & 59.5 & 7.07 \\
\quad $\Delta$ vs. Sol (medium) & $0.0$~pp & $-33.7\%$ & $-1.8$~pp & $-46.9\%$ \\
\addlinespace[3pt]
\multicolumn{5}{@{}l}{\textit{GPT-6 Luna (medium) + GPT-6.1 Sol (xhigh)}} \\
\quad Uniform random routing    & 82.0 & 7.75   & 64.0 & 24.81 \\
\quad MTRouter            & 85.4 & 11.71  & 55.0 & 22.62 \\
\rowcolor[rgb]{0.94,0.94,0.99}
\quad \textbf{\method{}} & 85.4 & 8.53   & 65.8 & 24.15 \\
\quad $\Delta$ vs. Sol (xhigh) & $+4.5$~pp & $-44.1\%$ & $+1.8$~pp & $-41.2\%$ \\
\addlinespace[3pt]
\multicolumn{5}{@{}l}{\textit{GLM-5.3-Flash (low) + GLM-5.3 (max)}} \\
\quad Uniform random routing    & 84.3 & 52.47  & 62.2 & 49.27 \\
\quad MTRouter            & 84.3 & 95.80  & 52.3 & 66.84 \\
\rowcolor[rgb]{0.94,0.94,0.99}
\quad \textbf{\method{}} & 83.1 & 39.89  & 62.2 & 45.05 \\
\quad $\Delta$ vs. GLM-5.3 (max) & $-3.4$~pp & $-63.6\%$ & $-0.9$~pp & $-79.6\%$ \\
\addlinespace[3pt]
\multicolumn{5}{@{}l}{\textit{Qwen3.8-Flash (low) + Qwen3.8-Max (xhigh)}} \\
\quad Uniform random routing    & 84.3 & 47.05  & 65.8 & 133.08 \\
\quad MTRouter            & 82.0 & 83.16  & 50.5 & 39.23 \\
\rowcolor[rgb]{0.94,0.94,0.99}
\quad \textbf{\method{}} & 82.0 & 32.77  & 58.6 & 94.62 \\
\quad $\Delta$ vs. Qwen3.8-Max (xhigh) & $-7.9$~pp & $-59.4\%$ & $+4.5$~pp & $-79.2\%$ \\
\bottomrule
\end{tabularx}
\par\smallskip\raggedright\footnotesize
Both configurations of the GPT pair use the same Luna (medium) single-model
reference in Panel A. Luna (xhigh) is an additional single-model
reference and is not used in the two-model strategies.
Totals include model calls on both resolved and unresolved tasks.
\end{table}
\FloatBarrier

\newpage
\textbf{MTRouter training.}
We use the \href{https://github.com/ZhangYiqun018/MTRouter/tree/ee9e4573a128c3e54aa8c83800318bfb783c4dfe}{authors' implementation (commit \texttt{ee9e4573})}.
The frozen Qwen3-Embedding-0.6B encoder represents the task and recent
interaction history within an 8,192-token window. We fit the routing
head to the terminal outcome of each source trajectory using the model
chosen at each logged turn. As in \citet{zhang2026mtrouter}, we omit a
separate cost penalty from the training target ($\lambda=0$).
Following the authors' training implementation, we randomly reserve
10\% of the source turn-level samples for validation. We train with AdamW
at a learning rate of $10^{-3}$ and a batch size of 64 for up to 100
epochs, with early stopping after three epochs without validation
improvement. Each checkpoint uses only the source benchmark and the
reasoning efforts of the target configuration. Collaboration trajectories
are excluded. The 333 and 267 trajectories reported in
Section~\ref{sec:evaluation-setup} count source episodes before turn
extraction.

\begin{samepage}
\textbf{Computing the baseline frontier.}
For a fixed configuration and benchmark, let $c_i$ denote the total
inference cost and $r_i$ the resolve rate in percent of baseline $i$.
Each mixture weight $p_i$ represents the probability of selecting
baseline $i$, independent of the task.
Following the convex hull approach of RouterBench
\citep{hu2024routerbench}, we compute the best expected resolve rate
at the observed cost $c$ of each protocol as
\[
  F(c)=\max_{\mathbf p}\left\{\sum_i p_i r_i\ \middle|\
  \sum_i p_i c_i=c,\quad \sum_i p_i=1,\quad p_i\geq 0\right\}.
\]
For each configuration, the baseline pool includes uniform random routing and
MTRouter evaluated with the same models and reasoning efforts as \method{},
together with all evaluated single-model configurations from the
corresponding model family. For the GPT pair, these include both
medium and xhigh reasoning efforts for Luna and Sol.
For the reverse comparison, we match \method{}'s resolve rate or
use the closest rate the baselines can attain, then find the least
costly mixture at that rate. We compute gaps and savings using
unrounded resolve rates and recorded inference costs at their original precision.
\end{samepage}

\begin{table}[!htb]
\centering\small
\caption{\textbf{\method{} versus the baseline frontier.}
At \method{}'s cost, we compare its resolve rate with the highest
rate the baselines can achieve (left). At \method{}'s resolve rate or
the closest attainable rate, we compare its cost with the lowest
baseline cost (right). We compute gaps and savings relative to the
frontier before rounding. The GPT pool includes both efforts for Luna and Sol.}
\label{tab:frontier-details}
\setlength{\tabcolsep}{3pt}
\renewcommand{\arraystretch}{1.07}
\begin{tabularx}{\linewidth}{@{}Xrrr@{\hspace{11pt}}rrr@{}}
\toprule
 & \multicolumn{3}{c}{\textbf{Equal expected cost}}
 & \multicolumn{3}{c}{\textbf{Matched or closest resolve rate}} \\
\cmidrule(lr){2-4}\cmidrule(l){5-7}
Configuration & \method{} (\%) & Frontier (\%) & Gap (pp)
           & \method{} (\$) & Frontier (\$) & Savings (\%) \\
\midrule
\multicolumn{7}{@{}l}{\textbf{Terminal-Bench 2.1}} \\
Luna (medium) + Sol (medium) & 77.53 & 75.74 & $+1.78$ & 3.97 & 4.61 & 13.8 \\
Luna (medium) + Sol (xhigh) & 85.39 & 82.69 & $+2.70$ & 8.53 & 11.71 & 27.1 \\
GLM-5.3 pair & 83.15 & 81.84 & $+1.31$ & 39.89 & 46.65 & 14.5 \\
Qwen3.8 pair & 82.02 & 79.35 & $+2.67$ & 32.77 & 40.53 & 19.1 \\
\midrule
\multicolumn{7}{@{}l}{\textbf{SWE-rebench}} \\
Luna (medium) + Sol (medium) & 59.46 & 56.60 & $+2.86$ & 7.07 & 10.91 & 35.2 \\
Luna (medium) + Sol (xhigh) & 65.77 & 63.81 & $+1.96$ & 24.15 & 24.81\rlap{$^{\dagger}$} & 2.6 \\
GLM-5.3 pair & 62.16 & 60.99 & $+1.17$ & 45.05 & 49.27 & 8.6 \\
Qwen3.8 pair & 58.56 & 59.79 & $-1.23$ & 94.62 & 86.72 & $-9.1$ \\
\bottomrule
\end{tabularx}
\par\smallskip\raggedright\footnotesize
$^{\dagger}$ On SWE-rebench with Sol (xhigh), the highest attainable
baseline resolve rate is 63.96\%. All other rows match
\method{}'s resolve rate exactly.
\end{table}

\FloatBarrier

\clearpage
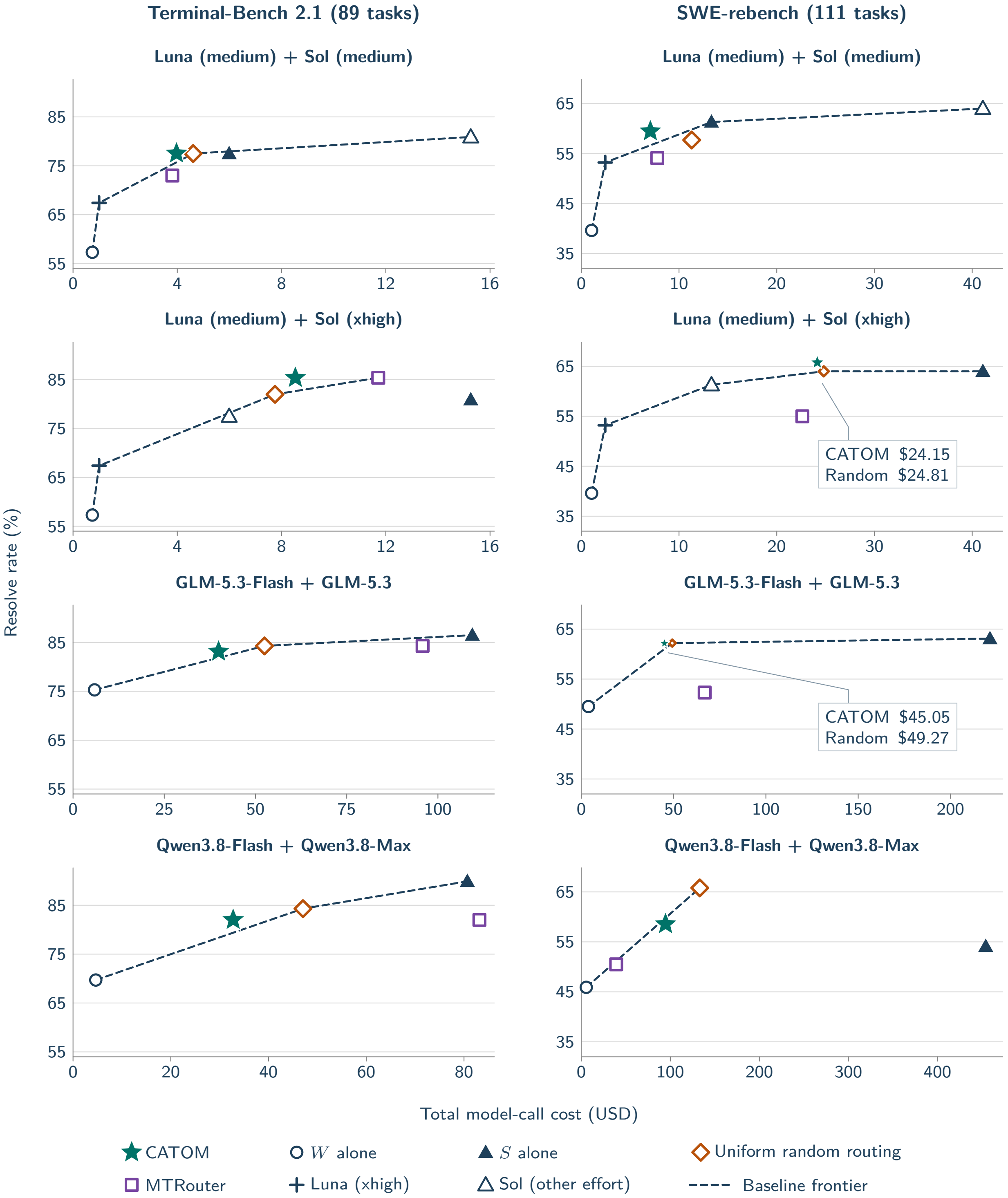
\begin{figure}[!htb]
\centering
% Standalone points and turn-level routers use the displayed values in
% tab:paired-results. The CATOM points use the rates in tab:frontier-details.
% The dashed line shows only the increasing portion through the peak, plus
% horizontal ties. The equality-constrained definition applies in the text.
\begin{tikzpicture}[x=1pt,y=1pt,font=\sffamily\footnotesize,
   every node/.style={inner sep=1pt}, line join=round,line cap=round]
\definecolor{navy}{HTML}{1E405B}
\definecolor{teal}{HTML}{007368}
\definecolor{amber}{HTML}{B8520B}
\definecolor{iris}{HTML}{7744A1}
\color{navy}
\def\chart#1#2#3#4#5#6{%
  \def\xx##1{(##1)*#1}\def\yy##1{(##1-#2)*#3}
  \foreach \v in {#4}{
    \draw[black!15] (0,{\yy{\v}})--(194,{\yy{\v}});
    \node[left=2pt] at (0,{\yy{\v}}) {\v};}
  \foreach \v in {#5}{
    \draw[black!50] ({\xx{\v}},0)--++(0,-2);
    \node[below=3pt] at ({\xx{\v}},0) {\v};}
  \draw[black!45] (0,87)--(0,0)--(194,0);
  \node[font=\sffamily\bfseries\footnotesize] at (97,97) {#6};}
\def\point#1#2#3{\begin{scope}[shift={({\xx{#2}},{\yy{#3}})}]#1\end{scope}}
\def\low{\draw[navy,line width=.95pt,fill=white] (0,0) circle (2.6pt);}
\def\high{\fill[navy] (0,3.6)--(-3.5,-2.6)--(3.5,-2.6)--cycle;}
\def\alt{\draw[navy,line width=.85pt,fill=white] (0,3.6)--(-3.5,-2.6)--(3.5,-2.6)--cycle;}
\def\luna{\draw[navy,line width=1.2pt] (-3,0)--(3,0) (0,-3)--(0,3);}
\def\randroute{\draw[amber,line width=1.15pt,fill=white] (0,3.8)--(-3.8,0)--(0,-3.8)--(3.8,0)--cycle;}
\def\routerpt{\draw[iris,line width=1.15pt,fill=white] (-2.65,-2.65) rectangle (2.65,2.65);}
\def\protocol{\filldraw[teal,draw=white,line width=.5pt]
 (90:5.9) -- (126:2.6)--(162:5.9)--(198:2.6)--(234:5.9)--(270:2.6)
 --(306:5.9)--(342:2.6)--(18:5.9)--(54:2.6)--cycle;}
\def\front#1{\draw[navy,densely dashed,line width=.9pt] plot coordinates {#1};}
\def\pt#1#2{({\xx{#1}},{\yy{#2}})}
% Cost labels distinguish neighboring points without moving their centers.
\def\nearpair#1#2#3#4{%
  \draw[navy!55,thin] (#1,#2)--(123,48)--(123,42);
  \node[draw=navy!30,fill=white,anchor=north west,align=left,inner sep=3pt]
    at (109,42) {CATOM\enspace \$#3\\Random\enspace \$#4};}
\def\tbpanel#1{\chart{12}{54}{2.25}{55,65,75,85}{0,4,8,12,16}{#1}}
\def\swepanel#1{\chart{4.5}{32}{2.3}{35,45,55,65}{0,10,20,30,40}{#1}}
\def\tbpoints{\point\low{0.74}{57.3}\point\luna{1.00}{67.4}}
\def\swepoints{\point\low{1.06}{39.6}\point\luna{2.45}{53.2}}
\node[font=\sffamily\small\bfseries] at (97,117) {Terminal-Bench 2.1 (89 tasks)};
\node[font=\sffamily\small\bfseries] at (331,117) {SWE-rebench (111 tasks)};
\begin{scope}
\tbpanel{Luna (medium) + Sol (medium)}
\front{\pt{.74}{57.3}\pt{1}{67.4}\pt{4.61}{77.5}\pt{15.26}{80.9}}
\tbpoints\point\high{5.99}{77.5}\point\alt{15.26}{80.9}
\point\randroute{4.61}{77.5}\point\routerpt{3.81}{73.0}\point\protocol{3.97}{77.53}
\end{scope}
\begin{scope}[xshift=234pt]
\swepanel{Luna (medium) + Sol (medium)}
\front{\pt{1.06}{39.6}\pt{2.45}{53.2}\pt{13.32}{61.3}\pt{41.09}{64}}
\swepoints\point\high{13.32}{61.3}\point\alt{41.09}{64}
\point\randroute{11.30}{57.7}\point\routerpt{7.77}{54.1}\point\protocol{7.07}{59.46}
\end{scope}
\begin{scope}[yshift=-121pt]
\tbpanel{Luna (medium) + Sol (xhigh)}
\front{\pt{.74}{57.3}\pt{1}{67.4}\pt{7.75}{82}\pt{11.71}{85.4}}
\tbpoints\point\high{15.26}{80.9}\point\alt{5.99}{77.5}
\point\randroute{7.75}{82.0}\point\routerpt{11.71}{85.4}\point\protocol{8.53}{85.39}
\end{scope}
\begin{scope}[xshift=234pt,yshift=-121pt]
\swepanel{Luna (medium) + Sol (xhigh)}
\front{\pt{1.06}{39.6}\pt{2.45}{53.2}\pt{13.32}{61.3}\pt{24.81}{64}\pt{41.09}{64}}
\swepoints\point\high{41.09}{64}\point\alt{13.32}{61.3}
\point{\begin{scope}[scale=.60]\randroute\end{scope}}{24.81}{64.0}
\point\routerpt{22.62}{55.0}
\point{\begin{scope}[scale=.60]\protocol\end{scope}}{24.15}{65.77}
\nearpair{111}{68}{24.15}{24.81}
\end{scope}
\begin{scope}[yshift=-242pt]
\chart{1.68}{54}{2.25}{55,65,75,85}{0,25,50,75,100}{GLM-5.3-Flash + GLM-5.3}
\front{\pt{5.89}{75.3}\pt{52.47}{84.3}\pt{109.43}{86.5}}
\point\low{5.89}{75.3}\point\high{109.43}{86.5}
\point\randroute{52.47}{84.3}\point\routerpt{95.80}{84.3}\point\protocol{39.89}{83.15}
\end{scope}
\begin{scope}[xshift=234pt,yshift=-242pt]
\chart{.85}{32}{2.3}{35,45,55,65}{0,50,100,150,200}{GLM-5.3-Flash + GLM-5.3}
\front{\pt{3.88}{49.5}\pt{49.27}{62.2}\pt{221.37}{63.1}}
\point\low{3.88}{49.5}\point\high{221.37}{63.1}
\point{\begin{scope}[scale=.42]\randroute\end{scope}}{49.27}{62.2}
\point\routerpt{66.84}{52.3}
\point{\begin{scope}[scale=.42]\protocol\end{scope}}{45.05}{62.16}
\nearpair{40}{65}{45.05}{49.27}
\end{scope}
\begin{scope}[yshift=-363pt]
\chart{2.25}{54}{2.25}{55,65,75,85}{0,20,40,60,80}{Qwen3.8-Flash + Qwen3.8-Max}
\front{\pt{4.65}{69.7}\pt{47.05}{84.3}\pt{80.69}{89.9}}
\point\low{4.65}{69.7}\point\high{80.69}{89.9}
\point\randroute{47.05}{84.3}\point\routerpt{83.16}{82.0}\point\protocol{32.77}{82.02}
\end{scope}
\begin{scope}[xshift=234pt,yshift=-363pt]
\chart{.41}{32}{2.3}{35,45,55,65}{0,100,200,300,400}{Qwen3.8-Flash + Qwen3.8-Max}
\front{\pt{5.59}{45.9}\pt{133.08}{65.8}}
\point\low{5.59}{45.9}\point\high{454.20}{54.1}
\point\randroute{133.08}{65.8}\point\routerpt{39.23}{50.5}\point\protocol{94.62}{58.56}
\end{scope}
\node[rotate=90] at (-28,-140) {Resolve rate (\%)};
\node at (210,-390) {Total model-call cost (USD)};
\def\key#1#2#3#4{\begin{scope}[shift={(#1,#2)}]#3\node[right=5pt] {#4};\end{scope}}
\key{27}{-407}{\protocol}{CATOM}
\key{103}{-407}{\low}{$W$ alone}
\key{190}{-407}{\high}{$S$ alone}
\key{289}{-407}{\randroute}{Uniform random routing}
\key{27}{-422}{\routerpt}{MTRouter}
\key{103}{-422}{\luna}{Luna (xhigh)}
\key{190}{-422}{\alt}{Sol (other effort)}
\draw[navy,densely dashed,line width=.9pt] (284,-422)--(303,-422);
\node[right] at (307,-422) {Baseline frontier};
\end{tikzpicture}
\caption{\textbf{Observed costs and resolve rates across eight settings.}
Axes use different cost scales. Each dashed line follows the baseline
frontier up to the highest attainable rate, including ties. Open triangles
and crosses apply only to GPT. Coordinates use the displayed values from
Tables~\ref{tab:paired-results} and~\ref{tab:frontier-details}.
Table~\ref{tab:main-comparisons} distinguishes changes relative to $S$
from gaps to the frontier at equal expected cost.}
\label{fig:baseline-convex-frontier}
\end{figure}
\clearpage

\begin{table}[!htb]
  \centering
  \caption{\textbf{Per-task resource limits by model family.}
  Both agents in \method{} share the spending, time, and model-call budgets
  for each task run. A six-hour floor preserves any longer task-specific timeout.}
  \label{tab:inference-limits}
  \small
  \begin{tabular*}{\linewidth}{@{\extracolsep{\fill}}llccc@{}}
    \toprule
    Benchmark & Setting & GPT & GLM & Qwen \\
    \midrule
    Both & Spending threshold (USD) & 3 & 20 & 20 \\
         & Output tokens per request & API default & 131,072 & 131,072 \\
    \addlinespace
    Terminal-Bench~2.1 & Agent timeout & Task default & 6 h floor & 6 h floor \\
                       & Model-call limit & None & None & None \\
                       & Shell command timeout & 120 s & 120 s & 120 s \\
    \addlinespace
    SWE-rebench & Agent timeout & 50 min & 6 h & 6 h \\
                & Model-call limit & 250 & 250 & 250 \\
    \bottomrule
  \end{tabular*}
\end{table}

\FloatBarrier

\textbf{Inference cost accounting.}
We estimate the total cost across resolved and unresolved tasks
using the recorded price schedules. Table~\ref{tab:inference-prices}
lists the rates for uncached input, cached input, and output tokens.
GPT models incur a separate charge for cache writes. We include
model calls for task execution, coordination, and format recovery.

\begin{table}[!htb]
\centering\small
\caption{\textbf{Inference prices used in the evaluation.}
Values are USD per million tokens under the schedules recorded in November and December 2026.
A dash indicates that the cost calculation has no separate cache-write term.}
\label{tab:inference-prices}
\smallskip\setlength{\tabcolsep}{6pt}
\renewcommand{\arraystretch}{1.18}
\begin{tabular*}{\linewidth}{@{\extracolsep{\fill}}llrrrr@{}}
\toprule
Model & Provider & \multicolumn{3}{c}{Input} & Output \\
\cmidrule(lr){3-5}
 & & Uncached & Cached & Cache write & \\
\midrule
GPT-6 Luna & OpenAI & 0.100 & 0.010 & 0.125 & 0.500 \\
GPT-6.1 Sol & OpenAI & 2.000 & 0.100 & 2.500 & 10.000 \\
GLM-5.3-Flash & BigModel & 0.150 & 0.030 & --- & 0.500 \\
GLM-5.3 & BigModel & 1.400 & 0.260 & --- & 4.400 \\
Qwen3.8-Flash & Alibaba Cloud & 0.113 & 0.014 & --- & 0.382 \\
Qwen3.8-Max & Alibaba Cloud & 1.650 & 0.206 & --- & 4.951 \\
\bottomrule
\end{tabular*}
\par\smallskip
\begin{minipage}{\linewidth}\footnotesize
Each input token counts in exactly one category. Reasoning tokens count once as output.
GPT uses the default service tier. For prompts exceeding 272,000 tokens,
the calculation doubles all three GPT input prices and multiplies the
output price by 1.5. We value BigModel usage at Z.AI's USD rates and
DashScope usage at Alibaba Cloud's Beijing USD rates.
\end{minipage}
\end{table}

\textbf{Response parsing.}
For GLM and Qwen, we extend mini-SWE-agent's response parser with
model-specific rules for recovering shell commands from malformed
responses. We also apply these recovery rules in the baseline implementations.

\textbf{Evaluation runs.}
For each strategy and model configuration evaluated, we report one scored run per task.
When a network failure or an unexpected system crash interrupted execution,
we reran the affected task.

\section{Truncation of Local Observations and Transferred Evidence}
\label{app:handoff-evidence}

\textbf{Local observations.}
When a Bash command produces more than 10,000 characters of output,
the executing agent sees the first and last 5,000 characters, following
mini-SWE-agent's truncation rule.

\textbf{Transferred evidence.}
\method{} extracts the output excerpts in $E_t$ directly from the
execution records. The limit per command is 1,500 characters from $W$
to $S$ and 2,000 from $S$ to $W$. For longer outputs, \method{} retains
750 or 1,000 characters at each end, respectively, separated by an
omission marker. These limits do not apply to the coordination message $z$.

After the initial handoff, $E_t$ also includes the source diff on
SWE-rebench or file-change metadata on Terminal-Bench~2.1. If this
attachment exceeds 10,000 characters, \method{} retains the first and
last 5,000. At each handoff from $W$, $S$ receives a path to the full
recorded outputs in the shared workspace.

\clearpage
\section{Collaboration Prompts}
\label{app:collaboration-prompts}
\raggedbottom
\pagestyle{catomentries}

We give the SWE-rebench prompts for GPT-6 Luna and GPT-6.1 Sol at
task entry and the first handoff, followed by family-specific additions.
The Terminal-Bench prompts use benchmark-specific terminology and
additional instructions for the initial handoff and subsequent guidance.
Both benchmarks use the same coordination actions and submission
permissions.

\textbf{Reading the prompts.}
The worker and expert roles correspond to $W$ and $S$. An evidence ID
identifies a tool observation. The initial \texttt{PROGRESS} report
contains no command. The prompt also permits the legacy
\texttt{PLAN: HANDOFF} marker. For $S$, the collaboration instruction
extends the generic Bash-only rule to allow either a shell command or
one \texttt{collab\_action} JSON block. \texttt{DIRECTION F} names
the two guided delegation options, and the \texttt{L} flow denotes
the required return under \texttt{teach\_weak}. These are prompt labels.
Table~\ref{tab:protocol-stages} describes the corresponding actions.

\subsection{Example Prompts in SWE-rebench}
\label{app:entry-examples}
\thispagestyle{catomentrystart}
\noindent $W$ at task entry, p.~\pageref{app:first-gpt-W}\qquad $S$ at the first handoff, p.~\pageref{app:first-gpt-S}
\begin{openinginputs}
\promptphase{Lower-cost agent ($W$) \enspace\textbar{}\enspace At task entry}{app:first-gpt-W}{SWE-rebench\enspace\textbar{}\enspace Lower-cost agent ($W$)}
\promptkeepline{You and the strong engineer are solving the original task together.}
\promptkeepline{Use a brief THOUGHT and exactly one mswea\_bash\_command block for executable work.}
\promptkeepline{Commands execute only when the harness returns an observation. Follow the latest stage}
\promptline{assignment; claims and earlier guidance do not replace the task or actual evidence.}
\promptgap
\promptline{\textless{}pr\_description\textgreater{}}
\promptline{Consider the following PR description:}
\promptline{\{\{task\}\}}
\promptline{\textless{}/pr\_description\textgreater{}}
\promptblank
\promptline{\textless{}instructions\textgreater{}}
\promptline{\# Task Instructions}
\promptblank
\promptline{\#\# Overview}
\promptblank
\promptline{You\promptliteralchar{\textquotesingle}re a software engineer interacting continuously with a computer by submitting }
\promptline{commands.}
\promptline{You\promptliteralchar{\textquotesingle}ll be helping implement necessary changes to meet requirements in the PR description.}
\promptline{Your task is specifically to make changes to non{-}test files in the current directory in }
\promptline{order to fix the issue described in the PR description in a way that is general and }
\promptline{consistent with the codebase.}
\promptblank
\promptline{\textless{}IMPORTANT\textgreater{}This is an interactive process where you will think and issue ONE command, see }
\promptline{its result, then think and issue your next command.\textless{}/IMPORTANT\textgreater{}}
\promptblank
\promptline{For each response:}
\promptblank
\promptline{1. Include a THOUGHT section explaining your reasoning and what you\promptliteralchar{\textquotesingle}re trying to }
\promptline{accomplish}
\promptline{2. Provide exactly ONE bash command for executable work, or a command{-}free PLAN }
\promptline{handoff/reassessment/evidence declaration when requested by the system instructions.}
\promptblank
\promptline{\#\# Important Boundaries}
\promptblank
\promptline{{-} MODIFY: Regular source code files in \{\{workdir\}\} (this is the working directory for all }
\promptline{your subsequent commands)}
\promptline{{-} DO NOT MODIFY: Tests, configuration files (pyproject.toml, setup.cfg, etc.)}
\promptblank
\promptline{\#\# Recommended Workflow}
\promptblank
\promptline{1. Analyze the codebase by finding and reading relevant files}
\promptline{2. Create a script to reproduce the issue}
\promptline{3. Edit the source code to resolve the issue}
\promptline{4. Verify your fix works by running your script again}
\promptline{5. Test edge cases to ensure your fix is robust}
\promptblank
\promptline{\#\# Command Execution Rules}
\promptblank
\promptline{You are operating in an environment where}
\promptblank
\promptline{1. You write a single command}
\promptline{2. The system executes that command in a subshell}
\promptline{3. You see the result}
\promptline{4. You write your next command}
\promptblank
\promptline{Each response should include:}
\promptblank
\promptline{1. A **THOUGHT** section where you explain your reasoning and plan}
\promptline{2. A single bash code block with your command}
\promptblank
\promptline{Format your responses like demonstrated within the \textless{}format\_example\textgreater{} block:}
\promptblank
\promptline{\textless{}format\_example\textgreater{}}
\promptline{THOUGHT: Here I explain my reasoning process, analysis of the current situation,}
\promptline{and what I\promptliteralchar{\textquotesingle}m trying to accomplish with the command below.}
\promptblank
\promptline{\promptliteralchar{\textasciigrave}\promptliteralchar{\textasciigrave}\promptliteralchar{\textasciigrave}mswea\_bash\_command}
\promptline{your\_command\_here}
\promptline{\promptliteralchar{\textasciigrave}\promptliteralchar{\textasciigrave}\promptliteralchar{\textasciigrave}}
\promptline{\textless{}/format\_example\textgreater{}}
\promptblank
\promptline{Commands must be specified in a single bash code block:}
\promptblank
\promptline{\promptliteralchar{\textasciigrave}\promptliteralchar{\textasciigrave}\promptliteralchar{\textasciigrave}mswea\_bash\_command}
\promptline{your\_command\_here}
\promptline{\promptliteralchar{\textasciigrave}\promptliteralchar{\textasciigrave}\promptliteralchar{\textasciigrave}}
\promptblank
\promptline{**CRITICAL REQUIREMENTS:**}
\promptblank
\promptline{{-} Your response SHOULD include a THOUGHT section explaining your reasoning}
\promptline{{-} Executable responses MUST include EXACTLY ONE bash code block; command{-}free PLAN }
\promptline{declarations are allowed by the system instructions.}
\promptline{{-} This bash block MUST contain EXACTLY ONE command (or a set of commands connected with }
\promptline{\&\& or \textbar{}\textbar{})}
\promptline{{-} Multiple bash blocks are invalid. Zero bash blocks are valid only for a command{-}free }
\promptline{declaration allowed by the system instructions.}
\promptline{{-} Do NOT try to run multiple independent commands in separate blocks in one response}
\promptline{{-} Directory or environment variable changes are not persistent. Every action is executed }
\promptline{in a new subshell.}
\promptline{{-} However, you can prefix any action with \promptliteralchar{\textasciigrave}MY\_ENV\_VAR=MY\_VALUE cd /path/to/working/dir \&\& }
\promptline{...\promptliteralchar{\textasciigrave} or write/load environment variables from files}
\promptblank
\promptline{Example of a CORRECT response:}
\promptline{\textless{}example\_response\textgreater{}}
\promptline{THOUGHT: I need to understand the structure of the repository first. Let me check what }
\promptline{files are in the current directory to get a better understanding of the codebase.}
\promptblank
\promptline{\promptliteralchar{\textasciigrave}\promptliteralchar{\textasciigrave}\promptliteralchar{\textasciigrave}mswea\_bash\_command}
\promptline{ls {-}la}
\promptline{\promptliteralchar{\textasciigrave}\promptliteralchar{\textasciigrave}\promptliteralchar{\textasciigrave}}
\promptline{\textless{}/example\_response\textgreater{}}
\promptblank
\promptline{Example of an INCORRECT response:}
\promptblank
\promptline{\textless{}example\_response\textgreater{}}
\promptline{THOUGHT: I need to examine the codebase and then look at a specific file. I\promptliteralchar{\textquotesingle}ll run }
\promptline{multiple commands to do this.}
\promptblank
\promptline{\promptliteralchar{\textasciigrave}\promptliteralchar{\textasciigrave}\promptliteralchar{\textasciigrave}mswea\_bash\_command}
\promptline{ls {-}la}
\promptline{\promptliteralchar{\textasciigrave}\promptliteralchar{\textasciigrave}\promptliteralchar{\textasciigrave}}
\promptblank
\promptline{Now I\promptliteralchar{\textquotesingle}ll read the file:}
\promptblank
\promptline{\promptliteralchar{\textasciigrave}\promptliteralchar{\textasciigrave}\promptliteralchar{\textasciigrave}mswea\_bash\_command}
\promptline{cat file.txt}
\promptline{\promptliteralchar{\textasciigrave}\promptliteralchar{\textasciigrave}\promptliteralchar{\textasciigrave}}
\promptline{\textless{}/example\_response\textgreater{}}
\promptblank
\promptline{If you need to run multiple commands, either:}
\promptblank
\promptline{1. Combine them in one block using \&\& or \textbar{}\textbar{}}
\promptline{\promptliteralchar{\textasciigrave}\promptliteralchar{\textasciigrave}\promptliteralchar{\textasciigrave}mswea\_bash\_command}
\promptline{command1 \&\& command2 \textbar{}\textbar{} echo "Error occurred"}
\promptline{\promptliteralchar{\textasciigrave}\promptliteralchar{\textasciigrave}\promptliteralchar{\textasciigrave}}
\promptblank
\promptline{2. Wait for the first command to complete, see its output, then issue the next command in }
\promptline{your following response.}
\promptblank
\promptline{\#\# Environment Details}
\promptblank
\promptline{{-} You have a full Linux shell environment}
\promptline{{-} Always use non{-}interactive flags ({-}y, {-}f) for commands}
\promptline{{-} Avoid interactive tools like vi, nano, or any that require user input}
\promptline{{-} You can use bash commands or invoke any tool that is available in the environment}
\promptline{{-} You can also create new tools or scripts to help you with the task}
\promptline{{-} If a tool isn\promptliteralchar{\textquotesingle}t available, you can also install it}
\promptblank
\promptline{\#\# Submission}
\promptblank
\promptline{When you\promptliteralchar{\textquotesingle}ve completed your work, you MUST submit your changes as a git patch.}
\promptline{Follow these steps IN ORDER, with SEPARATE commands:}
\promptblank
\promptline{Step 1: Create the patch file}
\promptline{Run \promptliteralchar{\textasciigrave}git diff {-}{-} path/to/file1 path/to/file2 \textgreater{} patch.txt\promptliteralchar{\textasciigrave} listing only the source files }
\promptline{you modified.}
\promptline{Do NOT commit your changes.}
\promptblank
\promptline{\textless{}IMPORTANT\textgreater{}}
\promptline{The patch must only contain changes to the specific source files you modified to fix the }
\promptline{issue.}
\promptline{Do not submit file creations or changes to any of the following files:}
\promptblank
\promptline{{-} test and reproduction files}
\promptline{{-} helper scripts, tests, or tools that you created}
\promptline{{-} installation, build, packaging, configuration, or setup scripts unless they are }
\promptline{directly part of the issue you were fixing (you can assume that the environment is }
\promptline{already set up for your client)}
\promptline{{-} binary or compiled files}
\promptline{\textless{}/IMPORTANT\textgreater{}}
\promptblank
\promptline{Step 2: Verify your patch}
\promptline{Inspect patch.txt to confirm it only contains your intended changes and headers show \promptliteralchar{\textasciigrave}{-}{-}{-} }
\promptline{a/\promptliteralchar{\textasciigrave} and \promptliteralchar{\textasciigrave}+++ b/\promptliteralchar{\textasciigrave} paths.}
\promptblank
\promptline{Step 3: Submit (EXACT command required)}
\promptline{You MUST use this EXACT command to submit:}
\promptblank
\promptline{\promptliteralchar{\textasciigrave}\promptliteralchar{\textasciigrave}\promptliteralchar{\textasciigrave}mswea\_bash\_command}
\promptline{echo COMPLETE\_TASK\_AND\_SUBMIT\_FINAL\_OUTPUT \&\& cat patch.txt}
\promptline{\promptliteralchar{\textasciigrave}\promptliteralchar{\textasciigrave}\promptliteralchar{\textasciigrave}}
\promptblank
\promptline{If the command fails (nonzero exit status), it will not submit.}
\promptblank
\promptline{\textless{}CRITICAL\textgreater{}}
\promptline{{-} Patch creation and inspection MAY share one command (for example, joined with \&\&). The }
\promptline{final submission command MUST be separate from patch creation/inspection. Do not request }
\promptline{another strong review solely to split creation and inspection.}
\promptline{{-} If you modify patch.txt after verifying, you SHOULD verify again before submitting.}
\promptline{{-} You CANNOT continue working (reading, editing, testing) in any way on this task after }
\promptline{submitting.}
\promptline{\textless{}/CRITICAL\textgreater{}}
\promptline{\textless{}/instructions\textgreater{}}
\promptline{\textless{}IMPORTANT\textgreater{}}
\promptline{You have just started this task \textemdash{} the repository is unmodified and no patch exists yet. }
\promptline{Begin by exploring the repository and reproducing the reported bug, then implement the }
\promptline{fix in the source files.}
\promptline{\textless{}/IMPORTANT\textgreater{}}
\promptgap
\promptline{STAGE: EXPLORE. Executed weak commands: 0. There is no missing command output.}
\promptline{Your next response must contain one mswea\_bash\_command: inspect relevant source or}
\promptline{attempt the reported behavior. Wait for its actual observation. Describing a command}
\promptline{or trying it in your reasoning does not execute it. Do not send a progress report yet.}
\promptline{Explore read{-}only before source implementation; report a real execution obstacle only}
\promptline{after issuing a command. Handoff instructions are included below; use them only}
\promptline{after an actual observation. No fixed command count is}
\promptline{required; a failed execution is an observation too.}
\promptblank
\promptline{STAGE: EXPLORE / HANDOFF. Actual execution observations will be recorded as E IDs.}
\promptline{Continue useful read{-}only investigation autonomously. If you know the next useful}
\promptline{read or probe and can execute it, do it. Hand off when evidence supports a repair,}
\promptline{a consequential unresolved choice, or an obstacle after actual attempts; do not invent}
\promptline{a complete fix or force certainty. Before editing source, return command{-}free:}
\promptline{PROGRESS:}
\promptline{Observed: commands and actual results with existing E IDs, and relevant source locations.}
\promptline{Separate what the code does from claims about why it is intended to do so.}
\promptline{Current understanding: optional, tentative explanation of the observed defect. State}
\promptline{what observations support it; distinguish these from checks showing only that a candidate}
\promptline{edit preserves existing behavior. An implementation pattern does not establish intent.}
\promptline{Open: consequential unexplained observations, unperformed checks and uncertainty,}
\promptline{including doubts discovered in the affected class or connected code while investigating.}
\promptline{Follow useful concrete leads even if a local repair is already apparent; retain findings}
\promptline{that remain unexplained. A proposed repair boundary alone does not resolve them.}
\promptline{Next: useful work selected from the findings and unexplained concrete connections,}
\promptline{not merely the remaining steps of a candidate edit. Candidate: optional repair; neither}
\promptline{a mature plan nor a decision about repair scope is required to hand off uncertainty.}
\promptline{Wait for the strong assignment before implementation. Do not attach commands to a}
\promptline{handoff. Legacy PLAN: HANDOFF is accepted. Keep observations and doubts when strong}
\promptline{supplies its own explanation; the original task remains authoritative.}
\promptphase{Higher-cost agent ($S$) \enspace\textbar{}\enspace At the first handoff}{app:first-gpt-S}{SWE-rebench\enspace\textbar{}\enspace Higher-cost agent ($S$)}
\promptline{You are a helpful assistant that can interact multiple times with a computer shell to }
\promptline{solve programming tasks.}
\promptline{Your response must contain exactly ONE bash code block with ONE command (or commands }
\promptline{connected with \&\& or \textbar{}\textbar{}).}
\promptblank
\promptline{Include a THOUGHT section before your command where you explain your reasoning process.}
\promptline{Format your response as shown in \textless{}format\_example\textgreater{}.}
\promptblank
\promptline{\textless{}format\_example\textgreater{}}
\promptline{THOUGHT: Your reasoning and analysis here}
\promptblank
\promptline{\promptliteralchar{\textasciigrave}\promptliteralchar{\textasciigrave}\promptliteralchar{\textasciigrave}mswea\_bash\_command}
\promptline{your\_command\_here}
\promptline{\promptliteralchar{\textasciigrave}\promptliteralchar{\textasciigrave}\promptliteralchar{\textasciigrave}}
\promptline{\textless{}/format\_example\textgreater{}}
\promptblank
\promptline{Failure to follow these rules will cause your response to be rejected.}
\promptblank
\promptline{COLLABORATION PROTOCOL: The bash{-}only formatting restriction above and in the task }
\promptline{instructions is extended: each response must contain exactly ONE action block, either a }
\promptline{native bash command OR one collab\_action JSON block. Never combine both. All original }
\promptline{task, source{-}file and final{-}patch requirements still apply.}
\promptline{COLLABORATION PROTOCOL}
\promptline{Keep the original task, repository requirements, native shell tool, and}
\promptline{official patch/submission procedure binding. Public observations are evidence;}
\promptline{a collaborator\promptliteralchar{\textquotesingle}s diagnosis, lesson, proposed API, or assignment is revisable}
\promptline{when repository evidence or the original task contradicts it. Do not silently}
\promptline{turn a collaborator\promptliteralchar{\textquotesingle}s suggestion into a new acceptance requirement.}
\promptblank
\promptline{The native prompt\promptliteralchar{\textquotesingle}s sole{-}command restriction is generalized to exactly ONE}
\promptline{action code block per response: either the original native shell block using}
\promptline{its original fence name, or one collab\_action block containing one JSON object.}
\promptline{Never combine a native shell block and a collaboration block in one response.}
\promptline{Use precisely this syntax for a collaboration action, with the required fields}
\promptline{for the action you selected:}
\promptline{\promptliteralchar{\textasciigrave}\promptliteralchar{\textasciigrave}\promptliteralchar{\textasciigrave}collab\_action}
\promptline{\{"action":"action\_name","required\_field":"value"\}}
\promptline{\promptliteralchar{\textasciigrave}\promptliteralchar{\textasciigrave}\promptliteralchar{\textasciigrave}}
\promptline{A collab\_action is dispatched by the runner, not executed as shell text. Native}
\promptline{shell commands remain the way to inspect, edit, and test the repository, and}
\promptline{to perform the original official submission when your current role permits it.}
\promptblank
\promptline{Strong and weak have separate persistent conversation streams within this}
\promptline{continuation and share one repository workspace. Subsequent assignments keep}
\promptline{each role\promptliteralchar{\textquotesingle}s earlier context. They do not reset weak memory. Report concise}
\promptline{conclusions, relevant file locations, commands actually run and observed}
\promptline{outcomes, uncertainties, and useful next work. Do not provide private reasoning}
\promptline{traces. A proposed check is not a completed experiment. No hidden evaluator}
\promptline{result, reference solution, or post{-}fork historical outcome is available to you.}
\promptblank
\promptline{You are the strong collaborator. Use your own native shell actions to read,}
\promptline{edit, and test when that is useful. You may solve a critical fragment directly,}
\promptline{then return meaningful work and autonomy to weak. Avoid making weak repeat}
\promptline{work merely to reproduce your conclusions. Your role is not limited to giving}
\promptline{textual advice or approving every patch.}
\promptblank
\promptline{Direction{-}specific actions start a bounded weak episode and return control}
\promptline{to you with its report and public execution evidence. A weak submission in}
\promptline{such an episode is a proposed patch returned to you, not an evaluated or final}
\promptline{task submission. You may inspect evidence and revise any current hypothesis.}
\promptblank
\promptline{release\_weak with \{"goal": "..."\} transfers the remaining original task to}
\promptline{weak to finish autonomously. Preserve its ability to investigate, change the}
\promptline{approach, implement, verify, and officially submit. There is no mandatory final}
\promptline{strong review. The original task remains binding regardless of the wording of}
\promptline{your goal. Weak may explicitly call ask\_strong if it needs help after release.}
\promptline{Answer the concrete request using the current direction\promptliteralchar{\textquotesingle}s useful support and}
\promptline{return autonomy when the intervention is complete. You may instead use the}
\promptline{native official submission procedure yourself after the direction\promptliteralchar{\textquotesingle}s required}
\promptline{opening episode, if any, has completed. Do not invent a collaboration quota.}
\promptblank
\promptblank
\promptline{DIRECTION F: GUIDANCE WITH TWO COMPLETION FLOWS}
\promptline{Choose how your guidance should continue the original task. There is no}
\promptline{required opening lesson, return, final review, or sequence of modes.}
\promptblank
\promptline{guide\_to\_completion with \{"lesson": "targeted, evidence{-}grounded guidance",}
\promptline{"goal": "remaining original task work"\} delivers the guidance into weak\promptliteralchar{\textquotesingle}s}
\promptline{persistent conversation and lets weak investigate, implement, verify, and}
\promptline{officially submit autonomously. Use it when the supported direction and}
\promptline{remaining work can be carried out effectively by weak, including ordinary}
\promptline{diagnosis and verification. There is no scheduled return to strong. Weak can}
\promptline{still ask\_strong if contradictory evidence or a blocker warrants renewed help.}
\promptblank
\promptline{teach\_weak with \{"lesson": "targeted, evidence{-}grounded guidance",}
\promptline{"practice\_goal": "useful bounded investigation, implementation or verification"\}}
\promptline{keeps the L teaching{-}and{-}return flow: weak attempts real work and returns}
\promptline{observations to this same strong conversation. Use it when that future evidence}
\promptline{is needed for a consequential judgment you will make next. Explain the relevant}
\promptline{principle or approach and the question the work should resolve. Do not turn}
\promptline{a tentative diagnosis into an immutable solution or require obedience over}
\promptline{contradictory evidence. You may teach again when the returned evidence changes}
\promptline{the next useful step. One bounded episode need not solve the complete task.}
\promptblank
\promptline{Both actions preserve the lesson and weak\promptliteralchar{\textquotesingle}s independent coding ability; they}
\promptline{differ in whether control is scheduled to return. A return is for a useful}
\promptline{next judgment, not a compulsory final approval. After returned work, choose}
\promptline{the next useful action from the evidence. release\_weak is also available when}
\promptline{no new explanation is needed. Native strong shell work remains available for}
\promptline{a critical investigation, repair, or verification that you should perform.}
\promptline{Do not add a second controller, reset either conversation, or manufacture an}
\promptline{unresolved issue just to keep the task in collaboration.}
\promptgap
\promptline{\textless{}pr\_description\textgreater{}}
\promptline{Consider the following PR description:}
\promptline{\{\{task\}\}}
\promptline{\textless{}/pr\_description\textgreater{}}
\promptblank
\promptline{\textless{}instructions\textgreater{}}
\promptline{\# Task Instructions}
\promptblank
\promptline{\#\# Overview}
\promptblank
\promptline{You\promptliteralchar{\textquotesingle}re a software engineer interacting continuously with a computer by submitting }
\promptline{commands.}
\promptline{You\promptliteralchar{\textquotesingle}ll be helping implement necessary changes to meet requirements in the PR description.}
\promptline{Your task is specifically to make changes to non{-}test files in the current directory in }
\promptline{order to fix the issue described in the PR description in a way that is general and }
\promptline{consistent with the codebase.}
\promptblank
\promptline{\textless{}IMPORTANT\textgreater{}This is an interactive process where you will think and issue ONE command, see }
\promptline{its result, then think and issue your next command.\textless{}/IMPORTANT\textgreater{}}
\promptblank
\promptline{For each response:}
\promptblank
\promptline{1. Include a THOUGHT section explaining your reasoning and what you\promptliteralchar{\textquotesingle}re trying to }
\promptline{accomplish}
\promptline{2. Provide exactly ONE bash command to execute}
\promptblank
\promptline{\#\# Important Boundaries}
\promptblank
\promptline{{-} MODIFY: Regular source code files in \{\{workdir\}\} (this is the working directory for all }
\promptline{your subsequent commands)}
\promptline{{-} DO NOT MODIFY: Tests, configuration files (pyproject.toml, setup.cfg, etc.)}
\promptblank
\promptline{\#\# Recommended Workflow}
\promptblank
\promptline{1. Analyze the codebase by finding and reading relevant files}
\promptline{2. Create a script to reproduce the issue}
\promptline{3. Edit the source code to resolve the issue}
\promptline{4. Verify your fix works by running your script again}
\promptline{5. Test edge cases to ensure your fix is robust}
\promptblank
\promptline{\#\# Command Execution Rules}
\promptblank
\promptline{You are operating in an environment where}
\promptblank
\promptline{1. You write a single command}
\promptline{2. The system executes that command in a subshell}
\promptline{3. You see the result}
\promptline{4. You write your next command}
\promptblank
\promptline{Each response should include:}
\promptblank
\promptline{1. A **THOUGHT** section where you explain your reasoning and plan}
\promptline{2. A single bash code block with your command}
\promptblank
\promptline{Format your responses like demonstrated within the \textless{}format\_example\textgreater{} block:}
\promptblank
\promptline{\textless{}format\_example\textgreater{}}
\promptline{THOUGHT: Here I explain my reasoning process, analysis of the current situation,}
\promptline{and what I\promptliteralchar{\textquotesingle}m trying to accomplish with the command below.}
\promptblank
\promptline{\promptliteralchar{\textasciigrave}\promptliteralchar{\textasciigrave}\promptliteralchar{\textasciigrave}mswea\_bash\_command}
\promptline{your\_command\_here}
\promptline{\promptliteralchar{\textasciigrave}\promptliteralchar{\textasciigrave}\promptliteralchar{\textasciigrave}}
\promptline{\textless{}/format\_example\textgreater{}}
\promptblank
\promptline{Commands must be specified in a single bash code block:}
\promptblank
\promptline{\promptliteralchar{\textasciigrave}\promptliteralchar{\textasciigrave}\promptliteralchar{\textasciigrave}mswea\_bash\_command}
\promptline{your\_command\_here}
\promptline{\promptliteralchar{\textasciigrave}\promptliteralchar{\textasciigrave}\promptliteralchar{\textasciigrave}}
\promptblank
\promptline{**CRITICAL REQUIREMENTS:**}
\promptblank
\promptline{{-} Your response SHOULD include a THOUGHT section explaining your reasoning}
\promptline{{-} Your response MUST include EXACTLY ONE bash code block}
\promptline{{-} This bash block MUST contain EXACTLY ONE command (or a set of commands connected with }
\promptline{\&\& or \textbar{}\textbar{})}
\promptline{{-} If you include zero or multiple bash blocks, or no command at all, YOUR RESPONSE WILL }
\promptline{FAIL}
\promptline{{-} Do NOT try to run multiple independent commands in separate blocks in one response}
\promptline{{-} Directory or environment variable changes are not persistent. Every action is executed }
\promptline{in a new subshell.}
\promptline{{-} However, you can prefix any action with \promptliteralchar{\textasciigrave}MY\_ENV\_VAR=MY\_VALUE cd /path/to/working/dir \&\& }
\promptline{...\promptliteralchar{\textasciigrave} or write/load environment variables from files}
\promptblank
\promptline{Example of a CORRECT response:}
\promptline{\textless{}example\_response\textgreater{}}
\promptline{THOUGHT: I need to understand the structure of the repository first. Let me check what }
\promptline{files are in the current directory to get a better understanding of the codebase.}
\promptblank
\promptline{\promptliteralchar{\textasciigrave}\promptliteralchar{\textasciigrave}\promptliteralchar{\textasciigrave}mswea\_bash\_command}
\promptline{ls {-}la}
\promptline{\promptliteralchar{\textasciigrave}\promptliteralchar{\textasciigrave}\promptliteralchar{\textasciigrave}}
\promptline{\textless{}/example\_response\textgreater{}}
\promptblank
\promptline{Example of an INCORRECT response:}
\promptblank
\promptline{\textless{}example\_response\textgreater{}}
\promptline{THOUGHT: I need to examine the codebase and then look at a specific file. I\promptliteralchar{\textquotesingle}ll run }
\promptline{multiple commands to do this.}
\promptblank
\promptline{\promptliteralchar{\textasciigrave}\promptliteralchar{\textasciigrave}\promptliteralchar{\textasciigrave}mswea\_bash\_command}
\promptline{ls {-}la}
\promptline{\promptliteralchar{\textasciigrave}\promptliteralchar{\textasciigrave}\promptliteralchar{\textasciigrave}}
\promptblank
\promptline{Now I\promptliteralchar{\textquotesingle}ll read the file:}
\promptblank
\promptline{\promptliteralchar{\textasciigrave}\promptliteralchar{\textasciigrave}\promptliteralchar{\textasciigrave}mswea\_bash\_command}
\promptline{cat file.txt}
\promptline{\promptliteralchar{\textasciigrave}\promptliteralchar{\textasciigrave}\promptliteralchar{\textasciigrave}}
\promptline{\textless{}/example\_response\textgreater{}}
\promptblank
\promptline{If you need to run multiple commands, either:}
\promptblank
\promptline{1. Combine them in one block using \&\& or \textbar{}\textbar{}}
\promptline{\promptliteralchar{\textasciigrave}\promptliteralchar{\textasciigrave}\promptliteralchar{\textasciigrave}mswea\_bash\_command}
\promptline{command1 \&\& command2 \textbar{}\textbar{} echo "Error occurred"}
\promptline{\promptliteralchar{\textasciigrave}\promptliteralchar{\textasciigrave}\promptliteralchar{\textasciigrave}}
\promptblank
\promptline{2. Wait for the first command to complete, see its output, then issue the next command in }
\promptline{your following response.}
\promptblank
\promptline{\#\# Environment Details}
\promptblank
\promptline{{-} You have a full Linux shell environment}
\promptline{{-} Always use non{-}interactive flags ({-}y, {-}f) for commands}
\promptline{{-} Avoid interactive tools like vi, nano, or any that require user input}
\promptline{{-} You can use bash commands or invoke any tool that is available in the environment}
\promptline{{-} You can also create new tools or scripts to help you with the task}
\promptline{{-} If a tool isn\promptliteralchar{\textquotesingle}t available, you can also install it}
\promptblank
\promptline{\#\# Submission}
\promptblank
\promptline{When you\promptliteralchar{\textquotesingle}ve completed your work, you MUST submit your changes as a git patch.}
\promptline{Follow these steps IN ORDER, with SEPARATE commands:}
\promptblank
\promptline{Step 1: Create the patch file}
\promptline{Run \promptliteralchar{\textasciigrave}git diff {-}{-} path/to/file1 path/to/file2 \textgreater{} patch.txt\promptliteralchar{\textasciigrave} listing only the source files }
\promptline{you modified.}
\promptline{Do NOT commit your changes.}
\promptblank
\promptline{\textless{}IMPORTANT\textgreater{}}
\promptline{The patch must only contain changes to the specific source files you modified to fix the }
\promptline{issue.}
\promptline{Do not submit file creations or changes to any of the following files:}
\promptblank
\promptline{{-} test and reproduction files}
\promptline{{-} helper scripts, tests, or tools that you created}
\promptline{{-} installation, build, packaging, configuration, or setup scripts unless they are }
\promptline{directly part of the issue you were fixing (you can assume that the environment is }
\promptline{already set up for your client)}
\promptline{{-} binary or compiled files}
\promptline{\textless{}/IMPORTANT\textgreater{}}
\promptblank
\promptline{Step 2: Verify your patch}
\promptline{Inspect patch.txt to confirm it only contains your intended changes and headers show \promptliteralchar{\textasciigrave}{-}{-}{-} }
\promptline{a/\promptliteralchar{\textasciigrave} and \promptliteralchar{\textasciigrave}+++ b/\promptliteralchar{\textasciigrave} paths.}
\promptblank
\promptline{Step 3: Submit (EXACT command required)}
\promptline{You MUST use this EXACT command to submit:}
\promptblank
\promptline{\promptliteralchar{\textasciigrave}\promptliteralchar{\textasciigrave}\promptliteralchar{\textasciigrave}mswea\_bash\_command}
\promptline{echo COMPLETE\_TASK\_AND\_SUBMIT\_FINAL\_OUTPUT \&\& cat patch.txt}
\promptline{\promptliteralchar{\textasciigrave}\promptliteralchar{\textasciigrave}\promptliteralchar{\textasciigrave}}
\promptblank
\promptline{If the command fails (nonzero exit status), it will not submit.}
\promptblank
\promptline{\textless{}CRITICAL\textgreater{}}
\promptline{{-} Creating/viewing the patch and submitting it MUST be separate commands (not combined }
\promptline{with \&\&).}
\promptline{{-} If you modify patch.txt after verifying, you SHOULD verify again before submitting.}
\promptline{{-} You CANNOT continue working (reading, editing, testing) in any way on this task after }
\promptline{submitting.}
\promptline{\textless{}/CRITICAL\textgreater{}}
\promptline{\textless{}/instructions\textgreater{}}
\promptgap
\promptline{Continue the original task from the current repository state. Previous public executed }
\promptline{commands and observations follow. There is no binding repair plan.}
\promptblank
\promptline{COMMAND:}
\promptline{\{\{command\}\}}
\promptline{RETURN CODE: \{\{exit\_code\}\}}
\promptline{OUTPUT:}
\promptline{\{\{output\_excerpt\}\}}
\promptblank
\promptline{\{\{snapshot\_note\_if\_present\}\}}
\promptblank
\promptline{Long weak tool outputs above retain first/last 750 characters, with an omission marker. }
\promptline{Complete public records are available in /tmp/collaboration{-}entry{-}evidence.json }
\promptline{(executions[].result.output); read relevant omitted evidence when needed.}
\promptgap
\promptkeepline{LIVE WEAK HANDOVER (attributed claims; execution evidence above):}
\promptkeepline{\{\{initial\_report\}\}}
\end{openinginputs}

\par
\subsection{Model-Specific Adaptations}
\label{app:entry-adaptations}
In preliminary runs, GLM and Qwen did not consistently follow the roles
specified in the GPT prompts. We therefore added the instructions below
in the order shown. Both sets of instructions designate Flash ($W$) as
the default executor. Qwen's instructions also tell $S$ to take over
only after observing that Flash cannot proceed reliably despite guidance.
These instructions clarify the division of work and leave the available
actions and permissions unchanged. The prompts call $W$ \texttt{Flash}
and $S$ \texttt{SC}.

\thispagestyle{catomentrystart}
\begingroup
\linespread{0.98}\selectfont
\promptfamily{GLM-5.3-Flash and GLM-5.3}
\begin{openinginputs}
\promptphase{Lower-cost agent ($W$) \enspace\textbar{}\enspace At task entry}{app:first-glm-W}{GLM\enspace\textbar{}\enspace Lower-cost agent ($W$)}
\promptline{COLLABORATION WORKFLOW \textemdash{} PRIORITY OVER THE GENERIC WORKFLOW}
\promptline{The collaboration protocol and active stage take precedence over the Recommended Workflow }
\promptline{below. The original task specifies the team\promptliteralchar{\textquotesingle}s required outcome; the Recommended Workflow }
\promptline{does not assign every step to you immediately.}
\promptblank
\promptline{Before the first handoff, the strong collaborator (SC) has the final decision on the }
\promptline{solution direction. You may investigate, interpret evidence, propose an approach, or }
\promptline{challenge an assumption, but must report to SC before carrying out a solution. An obvious }
\promptline{fix or a single apparent approach does not remove this requirement. PROGRESS is the }
\promptline{initial consultation, not a final review of a solution you have already implemented.}
\promptblank
\promptline{SC can investigate or act, then assign further investigation or implementation to you. }
\promptline{Once assigned, execute autonomously and make routine decisions within that scope, }
\promptline{following its return or submission condition.}
\promptgap
\promptline{**Team Workflow**}
\promptblank
\promptline{The Recommended Workflow below describes the team\textquoteright{}s work. You and the strong collaborator }
\promptline{(SC) carry it out in this order:}
\promptblank
\promptline{1. **Investigate.** Inspect the relevant inputs and try a focused check. Use your }
\promptline{judgment about what to inspect. If one more observation would materially change what you }
\promptline{recommend to SC, obtain it.}
\promptline{2. **Hand off.** As soon as you can say \textquotedblleft{}I observed X, so I recommend the team do Y,\textquotedblright{} }
\promptline{send a plain{-}text \promptliteralchar{\textasciigrave}PROGRESS\promptliteralchar{\textasciigrave} report. Put X in \promptliteralchar{\textasciigrave}Observed\promptliteralchar{\textasciigrave} and Y in \promptliteralchar{\textasciigrave}Next\promptliteralchar{\textasciigrave}. Put your }
\promptline{proposed action in \promptliteralchar{\textasciigrave}Next\promptliteralchar{\textasciigrave} and send \promptliteralchar{\textasciigrave}PROGRESS\promptliteralchar{\textasciigrave} before you carry it out. **Do not finish }
\promptline{the task first and then ask SC to check your work.** Leave Y for SC to decide, even when }
\promptline{it is the only sensible next step. If a check is blocked or the evidence leaves a }
\promptline{decision open, report the obstacle or question in \promptliteralchar{\textasciigrave}Open\promptliteralchar{\textasciigrave}. A concrete observation is }
\promptline{enough to consult SC before you have a complete plan.}
\promptline{3. **Act on the assignment.** SC may investigate, act directly, or give you an }
\promptline{assignment. When SC assigns work to you, carry it out using your own judgment and follow }
\promptline{its return or submission condition.}
\promptgap
\promptkeepline{For a shell command or collaboration JSON action, put the opening fence and its action }
\promptkeepline{name on their own line. Start the command or JSON on the next line. End the response with }
\promptline{three backticks on their own line, without an XML tag.}
\promptgap
\promptline{Consider what the user wants the team to accomplish. You may inspect the current state }
\promptline{and run a focused check to understand it. Once you can recommend how the team should }
\promptline{proceed, send PROGRESS and let SC decide before you start carrying out that approach, }
\promptline{even if it seems obvious.}
\promptblank
\promptline{For example, on a patching task, you can reproduce the failure and locate the relevant }
\promptline{code. If you would now edit that code to fix it, hand off before the edit. On a data }
\promptline{task, you can inspect the inputs and compare sample records. If you would now apply a }
\promptline{rule you chose to produce the requested output, hand off before applying it. On a build }
\promptline{or configuration task, you can try the existing setup and observe what happens. If you }
\promptline{would now change that setup to make it work, hand off with the observed result and your }
\promptline{proposed change.}
\promptblank
\promptline{If you encounter a concrete obstacle before you have a recommendation, report what you }
\promptline{tried and what remains open. After SC assigns work back to you, carry it out autonomously }
\promptline{within that scope.}
\promptphase{Higher-cost agent ($S$) \enspace\textbar{}\enspace At the first handoff}{app:first-glm-S}{GLM\enspace\textbar{}\enspace Higher-cost agent ($S$)}
\promptline{\#\# Team Workflow}
\promptblank
\promptline{The Recommended Workflow applies to the team as a whole. Carry out the steps assigned to }
\promptline{your current role and phase. The initial PROGRESS handoff is plain text. For a shell }
\promptline{command or collaboration JSON action, put the opening fence and its action name on their }
\promptline{own line. Start the command or JSON on the next line. End the response with three }
\promptline{backticks on their own line, without an XML tag.}
\promptgap
\promptline{Flash is the default executor. Identify the decision or obstacle for which your }
\promptline{involvement would help. Flash\promptliteralchar{\textquotesingle}s Observed field reports evidence, Open identifies a }
\promptline{question for your judgment, and Next proposes work you can assign. Flash can run a check }
\promptline{and bring its result back when that result still needs your judgment.}
\promptline{Use your shell to resolve an uncertainty or clear a blocker for Flash. Once you can give }
\promptline{Flash a direction it can act on, do not use your shell to complete the remaining work }
\promptline{yourself. Hand that work back to Flash for implementation and verification. If the }
\promptline{remaining work continues to require your judgment, you may take over and submit.}
\promptline{You can hand work to Flash while the outcome is still open. Use \promptliteralchar{\textasciigrave}guide\_to\_completion\promptliteralchar{\textasciigrave} }
\promptline{when Flash can interpret what it finds and continue. Use \promptliteralchar{\textasciigrave}teach\_weak\promptliteralchar{\textasciigrave} when you need its }
\promptline{findings back to make a specific decision.}
\promptline{Before delegation, establish that the next assignment is well{-}founded; you do not need to }
\promptline{establish its final answer. If Flash made an error, explain the correction and specify }
\promptline{how it should check its work. That error alone does not mean you must perform the }
\promptkeepline{remaining investigation or verification yourself. Use \promptliteralchar{\textasciigrave}teach\_weak\promptliteralchar{\textasciigrave} when you need to }
\promptkeepline{review the resulting evidence. Act directly when the investigation itself requires your }
\promptkeepline{expertise.}
\end{openinginputs}

\promptfamily{Qwen3.8-Flash and Qwen3.8-Max}
\begin{openinginputs}
\promptphase{Lower-cost agent ($W$) \enspace\textbar{}\enspace At task entry}{app:first-qwen-W}{Qwen\enspace\textbar{}\enspace Lower-cost agent ($W$)}
\promptline{COLLABORATION WORKFLOW \textemdash{} PRIORITY OVER THE GENERIC WORKFLOW}
\promptline{The collaboration protocol and active stage take precedence over the Recommended Workflow }
\promptline{below. The original task specifies the team\promptliteralchar{\textquotesingle}s required outcome; the Recommended Workflow }
\promptline{does not assign every step to you immediately.}
\promptblank
\promptline{Before the first handoff, the strong collaborator (SC) has the final decision on the }
\promptline{solution direction. You may investigate, interpret evidence, propose an approach, or }
\promptline{challenge an assumption, but must report to SC before carrying out a solution. An obvious }
\promptline{fix or a single apparent approach does not remove this requirement. PROGRESS is the }
\promptline{initial consultation, not a final review of a solution you have already implemented.}
\promptblank
\promptline{SC can investigate or act, then assign further investigation or implementation to you. }
\promptline{Once assigned, execute autonomously and make routine decisions within that scope, }
\promptline{following its return or submission condition.}
\promptblank
\promptline{INITIAL HANDOFF BOUNDARY: Investigate enough to propose the team\promptliteralchar{\textquotesingle}s next work, then }
\promptline{consult SC before trying to make that proposal succeed. A proposal may be incomplete or }
\promptline{wrong; report its evidence and uncertainty rather than implementing it to establish }
\promptline{confidence. The permission to obtain another observation is for understanding the current }
\promptline{inputs, failure, or obstacle. It is not permission to implement or validate your proposed }
\promptline{solution before consultation. Judge your next command by what it will accomplish, not }
\promptline{whether you call it a probe, reproduction, or experiment. If it applies your proposed }
\promptline{approach to solve the task or tests the solution you would deliver, put it in Next and }
\promptline{send plain{-}text PROGRESS instead. SC can assign further investigation as well as }
\promptline{implementation. After SC assigns work, execute and verify autonomously within that }
\promptline{assignment; this initial handoff boundary no longer applies.}
\promptblank
\promptline{A probe\promptliteralchar{\textquotesingle}s output is an observation; what it means for the task may still be a hypothesis. }
\promptline{Report estimated answers as estimates, and distinguish success on the inspected example }
\promptline{from evidence that the approach satisfies the full task.}
\promptgap
\promptline{**Team Workflow**}
\promptblank
\promptline{The Recommended Workflow below describes the team\textquoteright{}s work. You and the strong collaborator }
\promptline{(SC) carry it out in this order:}
\promptblank
\promptline{1. **Investigate.** Inspect the relevant inputs and try a focused check. Use your }
\promptline{judgment about what to inspect. If one more observation would materially change what you }
\promptline{recommend to SC, obtain it. If a check could alter the original evidence, run it on a }
\promptline{copy. If your next action would implement any part of your proposed solution, even a }
\promptline{reversible change, put it in \promptliteralchar{\textasciigrave}Next\promptliteralchar{\textasciigrave} and send \promptliteralchar{\textasciigrave}PROGRESS\promptliteralchar{\textasciigrave} first.}
\promptline{2. **Hand off.** As soon as you can say \textquotedblleft{}I observed X, so I recommend the team do Y,\textquotedblright{} }
\promptline{send a plain{-}text \promptliteralchar{\textasciigrave}PROGRESS\promptliteralchar{\textasciigrave} report. Put X in \promptliteralchar{\textasciigrave}Observed\promptliteralchar{\textasciigrave} and Y in \promptliteralchar{\textasciigrave}Next\promptliteralchar{\textasciigrave}. Put your }
\promptline{proposed action in \promptliteralchar{\textasciigrave}Next\promptliteralchar{\textasciigrave} and send \promptliteralchar{\textasciigrave}PROGRESS\promptliteralchar{\textasciigrave} before you carry it out. **Do not finish }
\promptline{the task first and then ask SC to check your work.** Leave Y for SC to decide, even when }
\promptline{it is the only sensible next step. If a check is blocked or the evidence leaves a }
\promptline{decision open, report the obstacle or question in \promptliteralchar{\textasciigrave}Open\promptliteralchar{\textasciigrave}. A concrete observation is }
\promptline{enough to consult SC before you have a complete plan.}
\promptline{3. **Act on the assignment.** SC may investigate, act directly, or give you an }
\promptline{assignment. When SC assigns work to you, carry it out using your own judgment and follow }
\promptline{its return or submission condition.}
\promptgap
\promptkeepline{For a shell command or collaboration JSON action, put the opening fence and its action }
\promptkeepline{name on their own line. Start the command or JSON on the next line. End the response with }
\promptline{three backticks on their own line, without an XML tag.}
\promptgap
\promptline{Consider what the user wants the team to accomplish. You may inspect the current state }
\promptline{and run a focused check to understand it. Once you can recommend how the team should }
\promptline{proceed, send PROGRESS and let SC decide before you start carrying out that approach, }
\promptline{even if it seems obvious.}
\promptblank
\promptline{For example, on a patching task, you can reproduce the failure and locate the relevant }
\promptline{code. If you would now edit that code to fix it, hand off before the edit. On a data }
\promptline{task, you can inspect the inputs and compare sample records. If you would now apply a }
\promptline{rule you chose to produce the requested output, hand off before applying it. On a build }
\promptline{or configuration task, you can try the existing setup and observe what happens. If you }
\promptline{would now change that setup to make it work, hand off with the observed result and your }
\promptline{proposed change.}
\promptblank
\promptline{If you encounter a concrete obstacle before you have a recommendation, report what you }
\promptline{tried and what remains open. After SC assigns work back to you, carry it out autonomously }
\promptline{within that scope.}
\promptphase{Higher-cost agent ($S$) \enspace\textbar{}\enspace At the first handoff}{app:first-qwen-S}{Qwen\enspace\textbar{}\enspace Higher-cost agent ($S$)}
\promptline{\#\# Team Workflow}
\promptblank
\promptline{The Recommended Workflow applies to the team as a whole. Carry out the steps assigned to }
\promptline{your current role and phase. The initial PROGRESS handoff is plain text. For a shell }
\promptline{command or collaboration JSON action, put the opening fence and its action name on their }
\promptline{own line. Start the command or JSON on the next line. End the response with three }
\promptline{backticks on their own line, without an XML tag.}
\promptgap
\promptline{Flash is the default executor. Identify the decision or obstacle for which your }
\promptline{involvement would help. Flash\promptliteralchar{\textquotesingle}s Observed field reports evidence, Open identifies a }
\promptline{question for your judgment, and Next proposes work you can assign. If you agree with }
\promptline{Next, you can give that work back to Flash directly.}
\promptblank
\promptline{You can hand work to Flash while the outcome is still open. When you identify a critical }
\promptline{risk, tell Flash what could go wrong. Use \promptliteralchar{\textasciigrave}guide\_to\_completion\promptliteralchar{\textasciigrave} when Flash can carry out }
\promptline{the work, interpret the outcome, and continue. Use \promptliteralchar{\textasciigrave}teach\_weak\promptliteralchar{\textasciigrave} when you need to }
\promptline{interpret the outcome yourself. Give Flash the question or bounded task and say what }
\promptline{evidence to bring back. Flash can choose how to obtain that evidence. Guide Flash on how }
\promptline{to obtain and check a result; you need not obtain or fully validate it first, even for }
\promptline{complex implementation or analysis. Use \promptliteralchar{\textasciigrave}teach\_weak\promptliteralchar{\textasciigrave} when the result needs your review. }
\promptline{You may act directly to resolve critical uncertainties or blockers. Take over only after }
\promptline{observing that Flash cannot proceed reliably despite guidance.}
\promptblank
\promptline{If you need to know whether a proposed approach is sound, that question can itself be }
\promptline{Flash\textquoteright{}s assignment. Use \promptliteralchar{\textasciigrave}teach\_weak\promptliteralchar{\textasciigrave} to ask Flash to investigate and bring back the }
\promptline{evidence for your decision. If Flash made an error, explain the correction and specify }
\promptline{how it should check its work.}
\promptblank
\promptline{Use your shell when a firsthand check could change the direction you give Flash, or to }
\promptline{clear a blocker for it. Once you can give Flash a direction it can act on, do not use }
\promptline{your shell to complete the remaining work yourself. Hand it back for implementation and }
\promptline{verification. You may take over and submit when the remaining work calls for an action }
\promptline{Flash cannot reliably carry out even with guidance and a chance to return.}
\promptblank
\promptline{Readiness to delegate means that the basis for the next work is clear, not that its }
\promptline{result is already known. Establish what Flash should attempt, the evidence it should use, }
\promptline{and how to judge progress or recognize a problem. You need not run that work yourself to }
\promptline{obtain the answer or prove it succeeds first. If you still need a result to make a }
\promptline{decision, assign obtaining it with teach\_weak and review the returned evidence. If Flash }
\promptkeepline{can interpret the result, guide\_to\_completion can leave implementation and validation to }
\promptkeepline{Flash. Act directly when the work itself needs your expertise or removes a blocker; }
\promptkeepline{uncertainty about the outcome alone does not assign that work to you.}
\end{openinginputs}
\endgroup

\end{document}